\documentclass[10pt,twocolumn,letterpaper]{article}

\usepackage{wacv}

\usepackage{graphicx}
\usepackage{amsmath}
\usepackage{amssymb}
\usepackage[accsupp]{axessibility}
\usepackage{booktabs}
\usepackage{hyphenat}
\usepackage{multirow}
\usepackage[most]{tcolorbox}
\usepackage{pifont}
\definecolor{paperink}{HTML}{0C2140}
\definecolor{paperlink}{HTML}{1F55A0}
\definecolor{papernormal}{HTML}{3B6AA8}
\definecolor{paperanomaly}{HTML}{E8502E}
\definecolor{papermuted}{HTML}{AAB6C4}
\newcommand{\xmark}{\mbox{\textcolor{papermuted}{\ding{55}}}}
\renewcommand{\checkmark}{\mbox{\textcolor{papernormal}{\ding{51}}}}
\usepackage{tikz}
\usetikzlibrary{positioning,shapes.misc}

\usepackage{xspace}    
\newcommand{\carlanomaly}{\nohyphens{CarlAnomaly}\xspace}
\newcommand{\resSampleAUPRDeepLab}{0.2}  %
\newcommand{\resSampleAUPRMaskTwoFormer}{2.4}  %
\newcommand{\resNumTestNormal}{107}  %
\newcommand{\resNumTestAnomaly}{520}  %
\newcommand{\resNumTest}{627}  %

\usetikzlibrary{calc}
\usepackage{forest}
\usepackage{graphicx}

\usepackage[pagebackref,breaklinks,colorlinks]{hyperref}
\hypersetup{citecolor=paperlink, linkcolor=paperlink, urlcolor=paperlink}

\usepackage[capitalize]{cleveref}
\crefname{section}{Sec.}{Secs.}
\Crefname{section}{Section}{Sections}
\Crefname{table}{Table}{Tables}
\crefname{table}{Tab.}{Tabs.}

\def\wacvPaperID{579}
\def\confName{WACV}
\def\confYear{2027}

\newcommand{\arxivnotice}{\AddToHookNext{shipout/background}{%
  \put(\dimexpr(\paperwidth-\textwidth)/2\relax,\dimexpr0.35in-\paperheight\relax){%
    \parbox[b]{\textwidth}{\centering\scriptsize Accepted version. To appear in the Proceedings of the IEEE/CVF Winter Conference on Applications of Computer Vision (WACV) 2027. \copyright\ 2027 IEEE. Personal use of this material is permitted. Permission from IEEE must be obtained for all other uses, in any current or future media, including reprinting/republishing this material for advertising or promotional purposes, creating new collective works, for resale or redistribution to servers or lists, or reuse of any copyrighted component of this work in other works.}}}}

\begin{document}
\arxivnotice
\title{CarlAnomaly: A Large-Scale Multimodal Anomaly Detection Benchmark\\ for Autonomous Driving}

\author{
\setcounter{footnote}{1}%
Konstantin Kirchheim$^{1,}$\thanks{Equal contribution.} \quad
Theo Langer$^{1,}$\footnotemark[2] \quad
Max Peter Ronecker$^{2}$\\
Benjamin Noack$^{1}$ \quad
Daniel Watzenig$^{2}$ \quad
Frank Ortmeier$^{1}$\\[4pt]
$^{1}$Otto von Guericke University Magdeburg \qquad
$^{2}$Graz University of Technology\\[2pt]
{\tt\small \{kirchhei, thlanger, ortmeier, benjamin.noack\}@ovgu.de}\\
{\tt\small daniel.watzenig@tugraz.at \quad max.ronecker@student.tugraz.at}
}

\maketitle

\begin{abstract}

Anomaly detection is essential for safe autonomous driving, yet existing benchmarks provide limited support for evaluating rare, diverse, and temporally evolving edge cases.
We introduce \carlanomaly, a large-scale synthetic benchmark for multimodal anomaly detection in autonomous driving.
Generated in CARLA, \carlanomaly provides synchronized RGB, depth, segmentation, LiDAR, GNSS, IMU, weather, collision, and driver-control data for human-verified normal and anomalous scenarios.
It enables controlled and reproducible evaluation of unknown objects, contextual anomalies, temporal anomalies, and covariate shifts at sample, sensor, timestep, and scenario levels.
Experiments with representative baselines show that the evaluated methods struggle to generalize across anomaly types and evaluation tiers, motivating methods that integrate
visual appearance, 3D geometry, temporal dynamics, and semantic scene understanding.
The dataset and other resources are available at \url{https://www.carlanomaly.de}.
\end{abstract}

\section{Introduction}
\label{sec:intro}

Autonomous vehicles operate in open-world environments where rare and unexpected events are unavoidable.
Although modern perception systems have achieved substantial progress in semantic segmentation~\cite{ronneberger2015u,lateef2019survey,kirillov2023segment} and object detection~\cite{liu2024grounding,Girshick2015}, they are typically trained and evaluated under assumptions that only partially reflect the long tail of real-world driving.
Unknown obstacles, familiar objects in implausible contexts, abnormal motion patterns, and abrupt environmental changes may all violate these assumptions.
If such anomalies remain undetected, downstream planning and control modules may make unsafe decisions.
Robust anomaly detection is therefore a central requirement for safe autonomous driving.

\begin{figure}[t]
    \centering
    \includegraphics[width=0.7\linewidth]{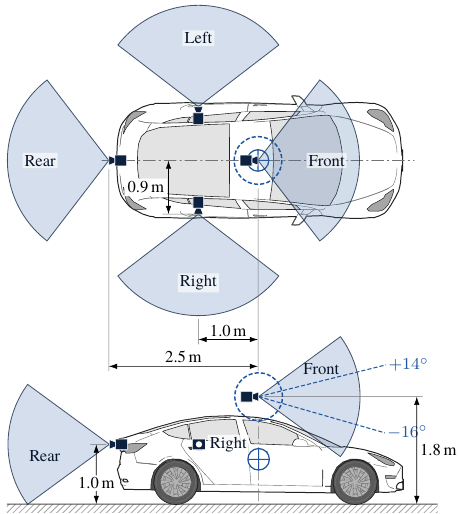}
    \caption{Sensor layout on the ego vehicle in \carlanomaly.
The four cameras face forward, backward, left, and right, with
overlapping fields of view.}
    \label{fig:sensor-setup}
\end{figure}

Despite its importance, progress in autonomous-driving anomaly detection is limited by the lack of benchmarks that combine temporal continuity, multimodal sensor data, and dense annotations with a broad range of anomaly categories and evaluation granularities.
Many video anomaly detection datasets are based on static surveillance cameras and focus on abnormal human activities, making them poorly aligned with the egocentric, multimodal setting of autonomous driving~\cite{Sultani2018,Mahadevan2010,Acsintoae2022}.
Conversely, widely used autonomous-driving datasets provide rich sensor recordings but primarily capture regular traffic scenarios and lack systematic anomaly annotations~\cite{Sun2020,Huang2018,Caesar2020}.
Road-anomaly datasets with dense labels are valuable for image-based anomaly segmentation, but they usually consist of single images and therefore cannot evaluate anomalies that emerge over time or detectors that combine multiple sensors~\cite{lis2019detecting,char2021segmentme,Blum2021,Hendrycks2019}.
Recent CARLA-based benchmarks introduce video anomalies in a driving context~\cite{tian2024latency,bogdoll2024anovox}, but they focus on unknown objects, include at most one temporal anomaly type, and cover neither contextual anomalies nor covariate shifts.

In this work, we introduce \carlanomaly, a large-scale multimodal benchmark for anomaly
detection in autonomous driving. 
We use CARLA~\cite{Dosovitskiy2017} to simulate events that are rare
or unsafe to stage in real traffic and record them with the sensor
setup shown in \cref{fig:sensor-setup}. 
\carlanomaly comprises over 13.5 hours of simulated driving, including
\resNumTest{} human-verified test scenarios of 30 seconds each.
The test scenarios cover unknown objects, contextual and temporal
anomalies, and covariate shifts.
These events call for different forms of evaluation:
road debris can be localized in an image or point cloud, whereas an
abrupt change in illumination is better characterized by when it occurs.

We evaluate representative anomaly detection baselines on \carlanomaly, including image-segmentation-based detection, point-cloud-segmentation-based detection, future-frame and feature prediction, and a simple late-fusion detector.
Our results show that existing methods exhibit complementary strengths: some perform well on localized appearance anomalies, while others better capture specific temporal or sensor-level effects.
However, none of the evaluated methods generalizes reliably across all anomaly types and evaluation levels.

In summary, our contributions are as follows:
\begin{itemize}
    \item We survey existing image and video anomaly detection datasets, with a particular focus on their suitability for autonomous driving.
    \item We introduce \carlanomaly, a large-scale multimodal benchmark with human-verified scenarios covering unknown-object, contextual, temporal, and covariate-shift anomalies.
    \item We define a multi-tier evaluation protocol covering sample-, sensor-, timestep-, and scenario-level anomaly detection.
    \item We benchmark representative anomaly detection methods and show that current approaches struggle to generalize across the diverse anomaly types covered by \carlanomaly.
\end{itemize}

\section{Background \& Related Work}
\label{sec:related_work}

\subsection{Types of Anomalies}
\label{sec:types-of-anomalies}

Anomalies in autonomous driving can arise from different sources.
Building on prior systematizations~\cite{breitenstein2020systematization,Bogdoll2022}, we distinguish four broad categories represented in \carlanomaly.
These categories can overlap.

\paragraph{Unknown Objects.}
We use the term \emph{unknown object} for an instance whose category
or appearance falls outside the range represented in the training data,
a form of object-level out-of-distribution (OOD)
novelty~\cite{yang2021generalized,kirchheim2026pytorch}.
Examples include animals or road debris from categories absent during
training. An instance of a familiar category can also qualify:
a vehicle may have an unfamiliar shape, or a traffic light may appear
unlit when all traffic lights in the training data are illuminated.

\paragraph{Covariate Shifts.}
Covariate shifts are changes in the input distribution that affect sensor data without necessarily changing the semantic scene content~\cite{yang2021generalized}.
Examples include noise, lens distortions, motion blur, illumination changes, or shifts in image style.
While mild shifts should ideally be handled robustly, severe or abrupt shifts may need to be detected explicitly.

\paragraph{Contextual Anomalies.}
Contextual anomalies~\cite{Chandola2009} occur when familiar objects appear in implausible or safety-critical contexts.
Examples include a car driving on the sidewalk, a pedestrian standing on a highway, or a traffic sign being transported by another vehicle.
Here, the object itself is known, but its relation to the surrounding scene violates expected driving semantics.

\paragraph{Temporal Anomalies.}
Temporal anomalies arise from inconsistencies across time.
A single frame may appear normal, while the sequence reveals abnormal behavior such as sudden stops, erratic trajectories, disappearing objects, abrupt weather transitions, or vehicles moving against traffic.
Such anomalies can only be detected from sequences, not from individual frames.

\subsection{Related Datasets}
\label{sec:existing_datasets}

We group related datasets according to whether they provide autonomous-driving context, temporal data, anomaly annotations, and multimodal sensor information.
A summary is provided in \cref{tab:dataset-survey}.

\paragraph{Autonomous-Driving Images with Anomalies.}
Several anomaly detection datasets target road scenes, including \emph{StreetHazards}~\cite{Hendrycks2019}, \emph{Fishyscapes}~\cite{Blum2021}, \emph{Fishyscapes Lost and Found}~\cite{Blum2021,Pinggera2016}, \emph{SegmentMeIfYouCan}~\cite{char2021segmentme}, \emph{Road Anomaly}~\cite{lis2019detecting}, and \emph{BDD-Anomaly}~\cite{Hendrycks2019}.
They provide dense pixel-level annotations and are widely used for anomaly segmentation.
However, they consist of individual images and therefore do not capture temporal dynamics, multimodal sensor information, or anomalies that only become apparent over time.

\paragraph{Video Datasets with Anomalies.}
Video anomaly detection has been studied extensively on datasets such as \emph{Subway}~\cite{Adam2008}, \emph{UCSD Pedestrian}~\cite{Mahadevan2010}, \emph{CUHK Avenue}~\cite{Lu2013}, \emph{ShanghaiTech}~\cite{Luo2017a}, \emph{UCF-Crime}~\cite{Sultani2018}, and \emph{UBnormal}~\cite{Acsintoae2022}.
These datasets contain temporal anomalies and abnormal events, but they are primarily based on static surveillance cameras and focus on pedestrian or public-space behavior.
As a result, they differ substantially from the egocentric, multimodal setting of autonomous driving.

\paragraph{Autonomous-Driving Video without Anomalies.}
Large-scale autonomous-driving datasets such as \emph{KITTI}~\cite{geiger2013vision}, \emph{ApolloScape}~\cite{Huang2018}, \emph{nuScenes}~\cite{Caesar2020}, and \emph{Waymo Open}~\cite{Sun2020} provide realistic driving sequences with rich sensor data, such as RGB cameras, LiDAR, ego poses or GNSS/IMU, and object annotations.
These datasets are valuable for perception, prediction, and sensor-fusion research.
However, they primarily contain regular driving scenarios and do not provide systematic anomaly annotations, limiting their use for supervised evaluation of anomaly detection methods.

\paragraph{Autonomous-Driving Video with Anomalies.}
The recently proposed \emph{Latency Aware} benchmark~\cite{tian2024latency} introduces video anomalies in an autonomous-driving context using CARLA.
However, it focuses on unknown-object anomalies, uses a single camera modality, and does not provide the additional sensors required to evaluate multimodal anomaly detection.
\emph{AnoVox}~\cite{bogdoll2024anovox} is closest to our work: it uses CARLA to provide RGB, depth, and LiDAR data with anomaly-free training data, unknown-object anomalies from 178 object classes, and a single temporal anomaly (sudden braking of a lead vehicle), evaluated in a voxel space shared across sensors.
In contrast, \carlanomaly additionally covers contextual anomalies, multiple temporal anomaly types, and covariate shifts, samples weather continuously rather than from discrete presets, includes GNSS and IMU, supports evaluation at the sample, sensor, timestep, and scenario levels, and provides fixed training and test splits with human-verified scenarios.

\begin{table*}[htb]
    \centering
    \caption{Overview of related datasets.
        \textit{AD} denotes autonomous-driving context and \textit{V} denotes video data.
        Annotation levels refer to the granularity of available labels, where pixel-level labels support dense evaluation, box- or grid-level labels provide coarser localization, and frame-level labels provide only temporal localization.
        \textit{Weather} denotes explicit weather information or metadata.
    }
    \label{tab:dataset-survey}
    \resizebox{\textwidth}{!}{%
    \begin{tabular}{lcc|cc|cccc|cccc}
    \toprule
    \textbf{Dataset} & \textbf{AD} & \textbf{V}
    & \multicolumn{2}{c|}{\textbf{Annotations}}
    & \multicolumn{4}{c|}{\textbf{Anomaly Types}}
    & \multicolumn{4}{c}{\textbf{Sensor Modalities}} \\
    & &
    & Resolution & Level
    & Unknown & Context & Temporal & Covariate
    & LiDAR & GNSS & IMU & Weather \\
    \midrule
    BDD-Anomaly \cite{Hendrycks2019} & $\checkmark$ & \xmark & $1280 \times 720$ & Pixel & $\checkmark$ & \xmark & \xmark & \xmark & \xmark & \xmark & \xmark & \xmark \\
    FS Static \cite{Blum2021} & $\checkmark$ & \xmark & $2048 \times 1024$ & Pixel & $\checkmark$ & \xmark & \xmark & \xmark & \xmark & \xmark & \xmark & \xmark \\
    StreetHazards \cite{Hendrycks2019} & $\checkmark$ & \xmark & $1280 \times 720$ & Pixel & $\checkmark$ & \xmark & \xmark & \xmark & \xmark & \xmark & \xmark & \xmark \\
    FS Lost and Found \cite{Blum2021, Pinggera2016} & $\checkmark$ & \xmark & $2048 \times 1024$ & Pixel & $\checkmark$ & \xmark & \xmark & \xmark & \xmark & \xmark & \xmark & \xmark \\
    Road Anomaly \cite{lis2019detecting} & $\checkmark$ & \xmark & $1280 \times 720$ & Pixel & $\checkmark$ & \xmark & \xmark & \xmark & \xmark & \xmark & \xmark & \xmark \\
    SMIYC-RoadAnomaly21 \cite{char2021segmentme} & $\checkmark$ & \xmark & $2048 \times 1024$ & Pixel & $\checkmark$ & \xmark & \xmark & \xmark & \xmark & \xmark & \xmark & \xmark \\
    SMIYC-Obstacle21 \cite{char2021segmentme} & $\checkmark$ & \xmark & $1920 \times 1080$ & Pixel & $\checkmark$ & \xmark & \xmark & \xmark & \xmark & \xmark & \xmark & \xmark \\
    \midrule
    Subway \cite{Adam2008} & \xmark & $\checkmark$ & $512 \times 384$ & Grid & \xmark & \xmark & $\checkmark$ & \xmark & \xmark & \xmark & \xmark & \xmark \\
    UCSD Ped1 \cite{Mahadevan2010} & \xmark & $\checkmark$ & $238 \times 158$ & Box & $\checkmark$ & $\checkmark$ & $\checkmark$ & \xmark & \xmark & \xmark & \xmark & \xmark \\
    UCSD Ped2 \cite{Mahadevan2010} & \xmark & $\checkmark$ & $360 \times 240$ & Box & $\checkmark$ & $\checkmark$ & $\checkmark$ & \xmark & \xmark & \xmark & \xmark & \xmark \\
    CUHK Avenue \cite{Lu2013} & \xmark & $\checkmark$ & $640 \times 360$ & Box & $\checkmark$ & \xmark & $\checkmark$ & \xmark & \xmark & \xmark & \xmark & \xmark \\
    ShanghaiTech \cite{Luo2017a} & \xmark & $\checkmark$ & $856 \times 480$ & Pixel & \xmark & $\checkmark$ & $\checkmark$ & \xmark & \xmark & \xmark & \xmark & \xmark \\
    UCF-Crime \cite{Sultani2018} & \xmark & $\checkmark$ & $320 \times 240$ & Frame & \xmark & \xmark & $\checkmark$ & \xmark & \xmark & \xmark & \xmark & \xmark \\
    UBnormal \cite{Acsintoae2022} & \xmark & $\checkmark$ & $\text{--} \times 720$ & Pixel & \xmark & $\checkmark$ & $\checkmark$ & \xmark & \xmark & \xmark & \xmark & \xmark \\
    \midrule
    KITTI \cite{geiger2013vision} & $\checkmark$ & $\checkmark$ & $1242 \times 375$ & Pixel & \xmark & \xmark & \xmark & \xmark & $\checkmark$ & $\checkmark$ & $\checkmark$ & \xmark \\
    ApolloScape \cite{Huang2018} & $\checkmark$ & $\checkmark$ & $3384 \times 2710$ & Pixel & \xmark & \xmark & \xmark & \xmark & $\checkmark$ & \xmark & \xmark & \xmark \\
    nuScenes \cite{Caesar2020} & $\checkmark$ & $\checkmark$ & $1600 \times 900$ & Box & \xmark & \xmark & \xmark & \xmark & $\checkmark$ & \xmark & $\checkmark$ & $\checkmark$ \\
    Waymo Open \cite{Sun2020} & $\checkmark$ & $\checkmark$ & $1920 \times 1280$ & Pixel & \xmark & \xmark & \xmark & \xmark & $\checkmark$ & \xmark & \xmark & $\checkmark$ \\
    \midrule
    Latency Aware \cite{tian2024latency} & $\checkmark$ & $\checkmark$ & $1920 \times 1080$ & Pixel & $\checkmark$ & \xmark & \xmark & \xmark & \xmark & \xmark & \xmark & \xmark \\
    AnoVox \cite{bogdoll2024anovox} & $\checkmark$ & $\checkmark$ & $768 \times 512$ & Pixel & $\checkmark$ & \xmark & $\checkmark$ & \xmark & $\checkmark$ & \xmark & \xmark & $\checkmark$ \\
    \carlanomaly (ours) & $\checkmark$ & $\checkmark$ & $1920 \times 1080$ & Pixel & $\checkmark$ & $\checkmark$ & $\checkmark$ & $\checkmark$ & $\checkmark$ & $\checkmark$ & $\checkmark$ & $\checkmark$ \\
    \bottomrule
\end{tabular}

    }
\end{table*}

\begin{figure*}
    \centering
    \includegraphics[width=\linewidth]{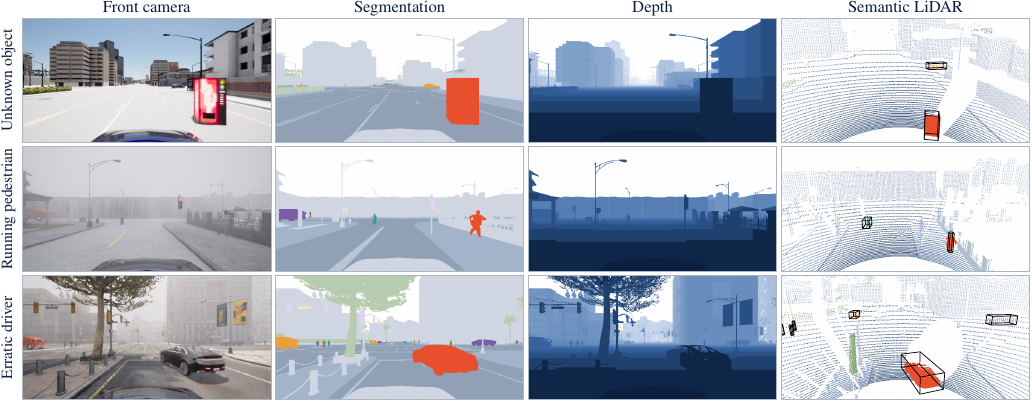}
\caption{Examples from \carlanomaly showing synchronized modalities for anomalous scenarios.
Each row corresponds to one timestep and shows the front RGB image, instance segmentation mask, logarithmic depth map, and semantic LiDAR point cloud.
For visualization, anomaly masks are overlaid in red on the instance segmentation masks and point-cloud renderings.
The examples illustrate an unknown object, a running pedestrian, and an erratic driver.}
    \label{fig:input-modalities}
\end{figure*}

\section{CarlAnomaly}
\label{sec:carla_anomaly_dataset}

\carlanomaly organizes anomaly detection around driving scenarios
recorded in CARLA, combining synchronized multimodal observations with
spatial and temporal anomaly annotations.
The training split contains only normal driving, while the test split
includes normal scenarios and scenarios containing anomalies of a
single type.
This organization supports per-type analyses spanning unknown objects,
contextual anomalies, temporal anomalies, and covariate shifts.
Evaluation spans four levels, from localizing anomalous pixels or
LiDAR points to identifying anomalous sensor readings, timesteps,
and entire scenarios.

\subsection{Sensor Setup}
\label{sec:sensor-setup}

All sensors are mounted on the ego vehicle and recorded synchronously at 10 FPS.
An overview of the sensor layout is shown in \cref{fig:sensor-setup}.

\paragraph{Cameras and Depth.}
We attach four RGB cameras to the ego vehicle, facing front, left, right, and rear.
Each camera records images at a resolution of $1920 \times 1080$ with a field of view of $105^\circ$, resulting in overlapping views between adjacent cameras.
For each camera, we additionally provide depth maps and instance segmentation masks.
The segmentation masks contain both semantic class labels and instance identifiers, enabling semantic, instance, and panoptic segmentation as well as the extraction of 2D bounding boxes.

\paragraph{LiDAR.}
We use CARLA's semantic LiDAR sensor to generate annotated 3D point clouds.
Each point contains geometric coordinates, a semantic class label, and an instance identifier that is consistent with the camera segmentation masks.
The LiDAR has 64 channels, a range of 120 meters, and a vertical field of view from $-16^\circ$ to $14^\circ$.
We additionally provide 3D bounding boxes for relevant traffic participants in KITTI format~\cite{geiger2013vision}.

\paragraph{Vehicle State and Environment.}
In addition to camera and LiDAR data, we record GNSS position, IMU measurements, weather parameters, collision events, and driver-control data.
The weather metadata includes sun position, precipitation, wind, and fog parameters.
The collision sensor logs involved actor IDs and collision intensity, while the control signals include throttle, brake, and steering commands issued by the CARLA traffic manager.

\subsection{Simulated Anomalies}
\label{sec:simulated-anomalies}

\carlanomaly contains nine anomaly types covering the categories introduced in \cref{sec:types-of-anomalies}.
An overview of the simulated anomalies is given in \cref{tab:simulated-anomalies}.
The table also indicates whether an anomaly can be represented by sample-level segmentation masks; temporal or global anomalies, such as disappearing actors or abrupt weather changes, contribute positives only at the timestep and scenario levels.

\begin{table*}[t]
    \centering
    \caption{Overview of simulated anomalies in \carlanomaly. The \emph{Mask} column indicates whether the anomaly is explicitly represented in the anomaly masks.
    Anomalies for which this is not the case contribute positives only at the timestep and scenario levels.
    }
    \label{tab:simulated-anomalies}
    \setlength{\tabcolsep}{3pt}
    \renewcommand{\arraystretch}{1.00}
    \resizebox{0.9\linewidth}{!}{%
    \begin{tabular}{llcl}
        \toprule
        \textbf{Type} & \textbf{Anomaly} & \textbf{Mask} & \textbf{Description} \\
        \midrule
        Unknown object
            & Turned-off traffic lights
            & \checkmark
            & Traffic lights turn off, which never occurs in training scenarios. \\
        \midrule
        Unknown object/
            & Debris spawn
            & \checkmark
            & Unknown objects or known objects in implausible places \\
        Contextual
            & & & suddenly appear on the road in front of the ego vehicle. \\
        \midrule
        Covariate/Temporal
            & Streetlight flickering
            & \xmark
            & Streetlights flicker rapidly, altering nighttime illumination. \\
        \midrule
        \multirow{6}{*}{Temporal}
            & Vanish actor
            & \xmark
            & A regularly driving vehicle disappears without physical cause. \\
            & Instant weather change
            & \xmark
            & Weather conditions change abruptly within a few timesteps. \\
            & Traffic light flickering
            & \checkmark
            & Traffic lights alternate erratically between red and green. \\
            & Traffic light yellow blinking
            & \checkmark
            & Traffic lights continuously blink yellow, resembling a failure mode. \\
            & Erratic driver
            & \checkmark
            & A car abruptly steers without apparent reason. \\
            & Running pedestrian
            & \checkmark
            & A pedestrian moves at high speed. \\
        \bottomrule
    \end{tabular}
    }
\end{table*}

\subsection{Evaluation Tiers}
\label{sec:anomaly-labeling}

\begin{figure*}
    \centering
    \includegraphics[width=0.92\linewidth]{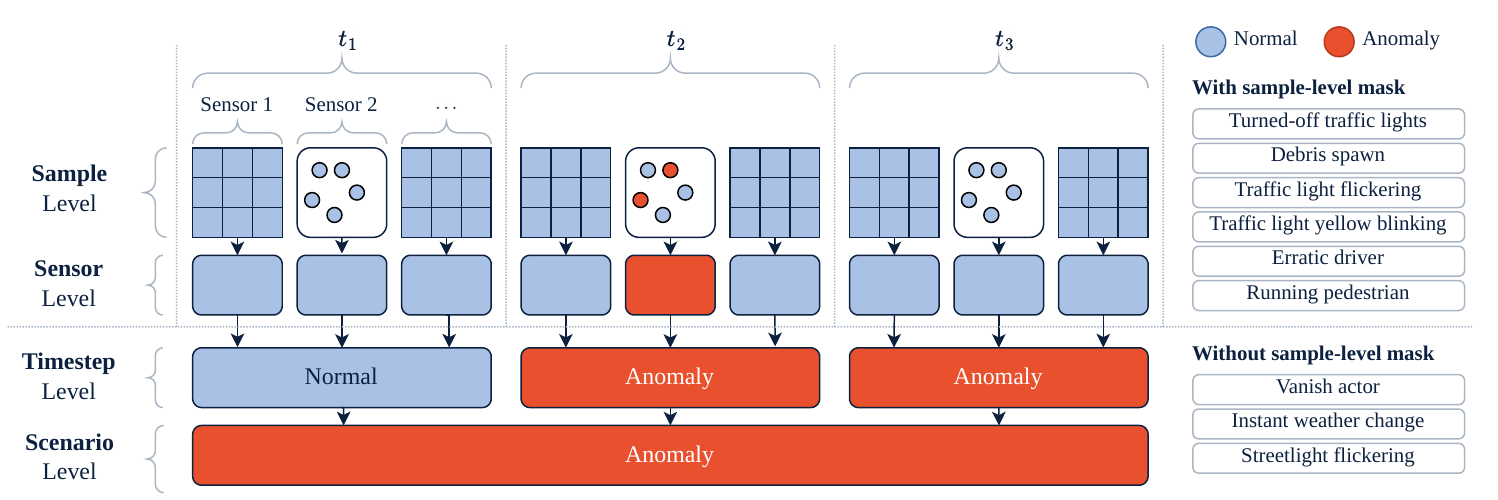}
    \caption{Evaluation tiers in \carlanomaly, from individual pixels
    or LiDAR points to entire driving scenarios.}
    \label{fig:anomaly-detection-composite}
\end{figure*}

\carlanomaly evaluates anomaly detection at four tiers, defined by the
unit that receives a score (\cref{fig:anomaly-detection-composite}).
Detectors may use temporal context at any tier, for example, to
recognize a flickering traffic light and score its pixels in the
current frame.

\paragraph{Sample Level.}
Each image pixel or LiDAR point receives a score. Ground-truth anomaly
masks provide the reference for evaluating spatial localization.

\paragraph{Sensor Level.}
Each sensor reading, such as an image or point cloud, receives one
score. Two cameras at the same timestep can therefore have different
labels if an anomalous object is visible in only one view.

\paragraph{Timestep Level.}
The synchronized readings at each timestep receive a single score,
allowing evaluation of when an event occurs. This includes events
such as streetlight flickering, for which changes in illumination
extend across the scene.

\paragraph{Scenario Level.}
The entire driving sequence receives one score. A scenario is labeled
anomalous if it contains at least one anomalous event.

We evaluate all anomaly types at the timestep and scenario levels.
Only types with spatial masks (\cref{tab:simulated-anomalies}) contribute positives at the sample and sensor levels;
readings from scenarios of the other types are treated as negatives.

\subsection{Dataset Composition}
\label{sec:dataset-composition}

The training split contains
101 normal driving scenarios of five minutes (3000 timesteps) each,
for a total of 8~h~25~min. The test split contains \resNumTest{}
scenarios of 30 seconds (300 timesteps) each, for a total of
5~h~13~min~30~s. Of these, \resNumTestNormal{} scenarios contain
only normal driving (53~min~30~s in total), and \resNumTestAnomaly{}
contain anomalous events (4~h~20~min of scenario footage).
Each anomalous scenario contains one or more events of a single type,
allowing detection rates to be compared across anomaly types.

Scenarios are generated across six CARLA towns and diverse environmental conditions.
We define three CARLA weather configurations covering clear, rainy, and foggy conditions, and sample random interpolations between pairs of configurations to obtain a continuous range of weather and lighting settings.
Weather remains constant within each training scenario, while abrupt weather changes are included as one anomaly type in the test split.

All released scenarios were independently reviewed by two of the authors and retained only under unanimous acceptance.
Most notably, reviewers ensured that each anomalous event is observable in the front-camera
sequence, which enables comparison with front-camera-based methods on the same
scenarios as multimodal detectors.
Further details are provided in the supplementary material.

\section{Experiments}
\label{sec:experiments}

We evaluate representative anomaly detection baselines on \carlanomaly to establish initial reference results and to analyze which anomaly types are captured by different modeling assumptions.
Our goal is not to exhaustively compare state-of-the-art methods, but to demonstrate the range of tasks supported by the benchmark and to identify failure modes of common anomaly detection strategies.

We consider five families of detectors: image-segmentation-based detection, point-cloud-segmentation-based detection, future-frame prediction, future-feature prediction, and late fusion.
All learned models are trained only on the normal training split and evaluated on the test split introduced in \cref{sec:dataset-composition}.
Higher-tier scores are obtained by fixed, untrained reductions: the maximum over pixels, points, or timesteps and the mean over tokens for V-JEPA~2. Late fusion uses its own reductions, described below.
These choices are deliberately simple; alternatives such as top-$k$ pooling, temporal smoothing, or learned fusion may perform better and are left to future work.

\subsection{Experimental Setup}
\label{sec:experimental-setup}

All learned baselines are trained only on the normal training split of \carlanomaly; no anomalous examples are used during training.
For model selection, we hold out 5\% of the training scenarios (10\% for Mask4Former) as a validation set using a fixed scenario-level split.
All image-based models operate on front-camera frames resized to $960 \times 540$, except V-JEPA~2, which requires $256 \times 256$ inputs.
The LiDAR model is trained on subsampled point clouds and evaluated on full point clouds.
Models are optimized with Adam~\cite{Kingma2014Adam} (DeepLabv3, frame prediction) or AdamW (Mask2Former, Mask4Former, V-JEPA~2) and a cosine annealing learning-rate schedule, except for Mask4Former, which uses a one-cycle schedule.
We report results using the metrics described in \cref{sec:metrics}.

\subsection{Baselines}
\label{sec:baselines}

We evaluate complementary anomaly detection strategies spanning RGB segmentation, LiDAR segmentation, future prediction, and late fusion.

\begin{table*}[t]
    \centering
    \caption{Anomaly detection performance of every baseline, pooled over the entire test split at each evaluation tier as defined in \cref{sec:metrics}.
    AUROC, AP, and FPR95 in percent; \textbf{bold} marks the best method per column (higher is better for AUROC/AP, lower for FPR95). ``--'' marks a tier at which a method does not operate. Random assigns uniformly random scores (mean and standard deviation over 30 seeds).
    }
    \label{tab:results-pooled}
    \resizebox{\textwidth}{!}{%
    \begin{tabular}{lcccccccccccc}
        \toprule
        \textbf{Method} & \multicolumn{3}{c}{\textbf{Sample-Level}} & \multicolumn{3}{c}{\textbf{Sensor-Level}} & \multicolumn{3}{c}{\textbf{Timestep-Level}} & \multicolumn{3}{c}{\textbf{Scenario-Level}} \\
        \cmidrule(lr){2-4} \cmidrule(lr){5-7} \cmidrule(lr){8-10} \cmidrule(lr){11-13}
        & AUROC & AP & FPR95 & AUROC & AP & FPR95 & AUROC & AP & FPR95 & AUROC & AP & FPR95 \\
        \midrule
        Random & 50.0\,{\scriptsize$\pm$0.0} & 0.0\,{\scriptsize$\pm$0.0} & 95.0\,{\scriptsize$\pm$0.0} & 49.9\,{\scriptsize$\pm$0.3} & 5.2\,{\scriptsize$\pm$0.1} & 95.0\,{\scriptsize$\pm$0.2} & 50.1\,{\scriptsize$\pm$0.2} & 10.5\,{\scriptsize$\pm$0.1} & 94.9\,{\scriptsize$\pm$0.1} & 49.6\,{\scriptsize$\pm$3.4} & 83.0\,{\scriptsize$\pm$1.3} & 94.7\,{\scriptsize$\pm$2.6} \\
        \midrule
        RGB DeepLabv3~\cite{chen2017rethinking} (MaxLogit) & \textbf{79.1} & 0.2 & \textbf{91.4} & 48.9 & 5.0 & 94.5 & 42.4 & 8.9 & 98.7 & 48.8 & 82.3 & 91.6 \\
        RGB Mask2Former~\cite{cheng2022masked} (RbA) & 42.4 & \textbf{2.4} & 99.7 & \textbf{64.4} & \textbf{17.7} & \textbf{89.2} & 58.8 & 18.6 & 92.3 & 58.4 & 88.7 & 93.5 \\
        LiDAR Mask4Former~\cite{yilmaz2024mask4former} (MaxLogit) & 56.6 & 0.0 & 99.6 & 48.4 & 5.1 & 95.3 & 48.8 & 10.1 & 95.1 & 46.2 & 82.2 & 92.5 \\
        RGB Frame Prediction~\cite{liu2018future} (MSE) & 73.6 & 0.1 & 99.9 & 49.9 & 5.0 & 94.2 & 49.8 & 11.4 & 95.7 & 59.0 & 87.5 & 90.7 \\
        RGB V-JEPA 2~\cite{assran2025v} (L2) & -- & -- & -- & 56.0 & 6.4 & 92.6 & 62.4 & 21.8 & 91.9 & 65.9 & 91.3 & \textbf{88.8} \\
        Late Fusion & -- & -- & -- & -- & -- & -- & \textbf{69.6} & \textbf{23.4} & \textbf{86.6} & \textbf{69.0} & \textbf{91.6} & 93.5 \\
        \bottomrule
    \end{tabular}}
\end{table*}

\begin{figure*}[t!]
    \centering
    \includegraphics[width=\linewidth]{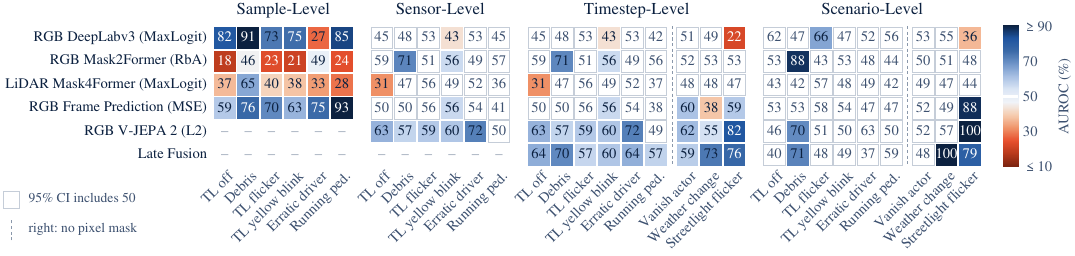}
\caption{AUROC in percent for different anomaly detectors across evaluation tiers.
White cells: 95\% bootstrap CI includes chance (50); no intervals at the sample level.
The baselines exhibit complementary strengths, but no method performs consistently well across all anomaly types and levels.
Sample-level performance does not necessarily translate to higher-level detection under our simple aggregation scheme.
}
    \label{fig:carlanomaly-auroc-results}
\end{figure*}

\paragraph{Image-Segmentation-Based Detection.}
We fine-tune a COCO-pretrained~\cite{Lin2015} DeepLabv3~\cite{chen2017rethinking} with a ResNet-50~\cite{he2016deep} backbone on front-camera semantic segmentation and use negative MaxLogit~\cite{Hendrycks2019} as the pixel-wise anomaly score. We additionally fine-tune a Cityscapes-pretrained~\cite{Cordts2016} Mask2Former~\cite{cheng2022masked} on \carlanomaly and evaluate it using the RbA anomaly score~\cite{nayal2023rba}.

\paragraph{LiDAR-Based Detection.}
For LiDAR, we train Mask4Former~\cite{yilmaz2024mask4former}, a transformer-based model for semantic and panoptic segmentation of sequential point clouds, on the normal training scenarios, using two consecutive ego-motion-compensated scans as input and scoring the points of the current scan. Following~\cite{nekrasov2025spotting}, point-wise anomaly scores are the negative MaxLogit~\cite{Hendrycks2019} of the semantic map, \ie, the per-class sum of query class probabilities weighted by mask probabilities.

\paragraph{Future-Frame Prediction.}
Following~\cite{liu2018future}, we train a U-Net-style model~\cite{ronneberger2015u} to predict the next front-camera frame from the preceding four frames. Pixel-wise squared prediction error serves as the anomaly score.

\paragraph{Future-Feature Prediction.}
We additionally evaluate V-JEPA~2~\cite{assran2025v} (ViT-L), which is pretrained to predict representations of masked video regions rather than raw pixels~\cite{bardes2024revisiting}. We keep the encoder frozen and fine-tune the predictor on normal driving clips to predict the representations of the next two frames from the preceding 16 frames, resized to $256\times256$ pixels. Anomaly scores are the L2 distances between predicted and observed tokens, averaged over a timestep's tokens. Since tokens cover large image regions, we report sensor-, timestep-, and scenario-level results only; the first 16 and last 12 timesteps of each test scenario (about 9\%) remain unscored.
They are excluded from pooled metrics, count toward TTD delays without raising alarms, and enter late fusion as zero.

\paragraph{Late Fusion.}
We construct a diagnostic late-fusion baseline that combines Mask2Former-RbA and V-JEPA~2 scores, normalized on held-out normal data, with collision information and a weather detector. The latter uses a ResNet-18~\cite{he2016deep} trained to predict the weather parameters from the front image and fires when its prediction, averaged over 10 timesteps, changes within 50 timesteps by more than its maximum on held-out normal data. At each timestep, we take the maximum over the four detectors. For the scenario score, we take the 95th percentile of each learned detector's timestep scores and the maximum of the collision and weather detectors, and fuse these again by their maximum.

\subsection{Metrics}
\label{sec:metrics}

At every tier, we treat anomalous units as positives, \ie, anomalous pixels or points, sensor readings and timesteps containing an anomaly, and anomalous scenarios. All remaining units of the test split, including those of normal scenarios, are negatives.
We report AUROC~\cite{Fawcett2006}, average precision (AP)~\cite{Davis2006}, and the false positive rate at a true positive rate of 95\% (FPR95).
Unlike AUROC, AP depends on the fraction of positives, which a random detector attains in expectation (see \cref{tab:results-pooled}). Since most test scenarios are anomalous, AP is high even for uninformative detectors.

At the sample level, metrics are computed over all labeled samples in the test split: pixels of the front camera for image-based methods and LiDAR points for point-cloud-based methods.
At the sensor, timestep, and scenario levels, metrics are computed over all sensor readings, timesteps, and scenarios in the test split, respectively.
We refer to these as \emph{pooled} metrics: each tier forms a single binary detection problem over the entire test split, rather than averaging per-scenario or per-type scores.

\paragraph{Time to Detection.}
A detector may flag an anomalous scenario only long after the anomaly has started.
To measure how quickly it responds, we record the time from the first anomalous timestep to the first alarm at or after it.

To compare detectors at a common false positive bound, we choose for each detector the lowest threshold $\tau$ such that at most a fraction $\alpha$ (\eg, 1\%) of the \resNumTestNormal{} normal test scenarios raise any alarm, \ie, contain a score above $\tau$.\footnote{As with FPR95, we select this operating point on test data for benchmark comparison. Deployment would require separate calibration data.}
We bound false alarms per scenario rather than per timestep, because a detector has many opportunities to raise an alarm during a drive:
at the same per-timestep false positive rate, a detector whose scores fluctuate independently over time raises alarms in more normal scenarios.

In each anomalous scenario, the first score above $\tau$ at or after the onset determines the detection delay; earlier alarms are ignored.
Alarms after the anomaly has ended also count, so TTD is a scenario-level measure.
If the detector raises no alarm, the delay runs until the end of the scenario, so missed anomalies remain part of the evaluation.
We report this mean capped delay together with the fraction of anomalous scenarios detected, since a long mean delay can reflect either late alarms or missed anomalies.

\subsection{Results and Observations}
\label{sec:results}

\Cref{tab:results-pooled} reports pooled performance at each evaluation
tier, and \cref{fig:carlanomaly-auroc-results} breaks down AUROC by
anomaly type. 
Additional results are provided in the supplementary material.
Overall, the detectors identify different subsets of anomalous
scenarios: at a scenario-level FPR of 5\%, the pairwise Jaccard index
between sets of detected anomalous scenarios is at most 0.27.

At the sample level, the ranking of the two RGB segmentation baselines
depends on the metric. DeepLabv3 achieves higher AUROC and lower FPR95,
whereas Mask2Former achieves higher AP
(\resSampleAUPRMaskTwoFormer\% versus \resSampleAUPRDeepLab\%).
The results on the running-pedestrian anomaly (a type that is hard to recognize from a single frame) 
illustrate a limitation of pooled pixel
AUROC: DeepLabv3 assigns elevated scores to pedestrians in general, even during
normal walking. Running pedestrians therefore rank above many road and
vehicle pixels, yielding above-chance AUROC even though their scores
are no higher than those of ordinary pedestrians.

At the sensor level, Mask2Former performs best among the single-modality
baselines, largely due to its performance on debris. It also achieves
the highest timestep-level AUROC for debris. 
An onset analysis shows that its score rises when debris
appears and remains elevated while the object is in view, largely
irrespective of its image size. This result is consistent with its weaker
pixel-level localization because a single high-scoring pixel suffices
to raise the image score under maximum pooling.

The onset analysis reveals different responses from the video and LiDAR
models. V-JEPA~2 produces score peaks when the streetlights switch, with
lower scores between successive switches. Mask4Former shows little
change in score at debris onset, although the LiDAR records points
from the debris in 98\% of anomalous timesteps in debris scenarios.
The object's presence in the point cloud therefore rarely translates
into a detectable change in this model's score.

Late fusion achieves the highest pooled AUROC and AP at both the
timestep and scenario levels. Its components respond to different
events: the weather detector yields near-perfect scenario-level
discrimination for abrupt weather changes, while V-JEPA~2 responds
to changes in street lighting.
At the timestep level, fusion performs similarly to its strongest component for most anomaly types, but falls behind V-JEPA~2 for streetlight flickering and erratic drivers.
For streetlight flickering, high scores from other components on normal timesteps reduce the separation between normal and anomalous timesteps.
At the scenario level, fusion falls behind its strongest component for most types other than weather changes, most clearly for debris, streetlight flickering, and erratic drivers.

\paragraph{Time to Detection.}
\Cref{tab:ttd-results} reports time to detection (TTD) at a target
scenario-level false positive rate of $\alpha = 1\%$.
For uniformly random scores, we report the mean and standard deviation
over 30 seeds.
V-JEPA~2 detects the most anomalous scenarios and
achieves the shortest mean capped delay.
However, mean capped delays are high across all methods because most anomalous
scenarios go undetected at this operating point. 
Furthermore, as each miss contributes the full interval from onset to the end of the scenario,
an early missed event contributes a longer delay than a late one.

The detectors also respond to different subsets of scenarios.
V-JEPA~2 responds to individual light switches, whereas nearly all
late-fusion detections are weather changes. Even among detected events,
response times therefore describe a different mix of scenarios for each
method. 
Consequently, TTD should always be interpreted jointly with the detection rate
and the types of events each method detects.

\begin{table}[t]
\centering
\caption{Detection rate and mean capped time to detection (TTD) for $\alpha=1\%$. 
Delays are measured from anomaly onset,
with missed detections assigned the remaining scenario duration.
}
\label{tab:ttd-results}
\footnotesize
\setlength{\tabcolsep}{2pt}
\begin{tabular}{lrr}
\toprule
\textbf{Method} & \textbf{Detected (\%)} & \textbf{TTD mean (s)} \\
\midrule
RGB V-JEPA 2~\cite{assran2025v} (L2) & \textbf{25.4} & \textbf{14.55} \\
Late Fusion & 20.0 & 18.01 \\
RGB Mask2Former~\cite{cheng2022masked} (RbA) & 16.3 & 17.08 \\
RGB Frame Prediction~\cite{liu2018future} (MSE) & 4.0 & 19.74 \\
LiDAR Mask4Former~\cite{yilmaz2024mask4former} (MaxLogit) & 1.5 & 20.03 \\
RGB DeepLabv3~\cite{chen2017rethinking} (MaxLogit) & 0.6 & 20.05 \\
\midrule
Random & 1.3\,{\scriptsize$\pm$1.1} & 20.01\,{\scriptsize$\pm$0.12} \\
\bottomrule
\end{tabular}
\end{table}

\section{Limitations \& Future Work}
\label{sec:limitations}

\carlanomaly is a simulation-based benchmark and therefore does not capture the full appearance, sensor characteristics, traffic behavior, or long-tail variability of real-world driving. Its results should be interpreted as comparative evidence about detector capabilities under controlled conditions rather than as direct estimates of deployment performance. Future work could study this sim-to-real gap by translating CARLA imagery toward real driving domains~\cite{pasios2025carla2real} or rendering with NVIDIA Cosmos-Transfer1 and NuRec, and testing whether detector rankings remain stable.

The anomaly distribution is constructed rather than sampled from real traffic. Scenarios isolate a single anomaly type, and anomalous cases are intentionally overrepresented to enable statistically meaningful evaluation without requiring substantially more normal driving data. This supports controlled per-type analysis but does not reproduce real-world anomaly priors or long-tail events. More realistic priors and mixed-anomaly scenarios are natural extensions.

Finally, some annotation and sensor-scope limitations remain. Sample-level masks are derived from CARLA actor IDs and may differ from human notions of the anomalous region, while occasional simulator artifacts occur. 
Requiring anomalies to be clearly visible in the front camera at some point favors visually observable events and excludes cases detectable primarily through side/rear cameras, LiDAR, vehicle dynamics, or cross-modal inconsistencies.
Our baselines operate on downsampled front-camera images; full-resolution and multi-camera variants may further improve performance.

\section{Conclusion}
\label{sec:conclusion}

We introduced \carlanomaly, a synthetic, large-scale multimodal benchmark for anomaly detection in autonomous driving.
It covers unknown-object, contextual, temporal, and covariate-shift anomalies and supports evaluation at sample, sensor, timestep, and scenario levels.
Our experiments show that the evaluated anomaly detection strategies capture different subsets of anomalies but do not generalize reliably across all types and tiers.
In particular, localized appearance-based methods struggle with temporal anomalies, while naive score aggregation is insufficient for robust higher-level detection.
These results motivate methods that integrate visual appearance, 3D geometry, temporal dynamics, and semantic scene understanding.

{\small
\bibliographystyle{ieee_fullname}
\bibliography{literatur}

\begin{thebibliography}{10}\itemsep=-1pt

\bibitem{Acsintoae2022}
Andra Acsintoae, Andrei Florescu, Mariana-Iuliana Georgescu, Tudor Mare, Paul
  Sumedrea, Radu~Tudor Ionescu, Fahad~Shahbaz Khan, and Mubarak Shah.
\newblock {UBnormal}: New benchmark for supervised open-set video anomaly
  detection.
\newblock In {\em IEEE/CVF Conference on Computer Vision and Pattern
  Recognition (CVPR)}, page 20111–20121, June 2022.

\bibitem{Adam2008}
Amit Adam, Ehud Rivlin, Ilan Shimshoni, and Daviv Reinitz.
\newblock Robust real-time unusual event detection using multiple
  fixed-location monitors.
\newblock {\em IEEE Transactions on Pattern Analysis and Machine Intelligence},
  30(3):555–560, Mar. 2008.

\bibitem{assran2025v}
Mido Assran, Adrien Bardes, David Fan, Quentin Garrido, Russell Howes, Matthew
  Muckley, Ammar Rizvi, Claire Roberts, Koustuv Sinha, Artem Zholus, et~al.
\newblock V-{JEPA} 2: Self-supervised video models enable understanding,
  prediction and planning.
\newblock {\em arXiv preprint arXiv:2506.09985}, 2025.

\bibitem{bardes2024revisiting}
Adrien Bardes, Quentin Garrido, Jean Ponce, Xinlei Chen, Michael Rabbat, Yann
  LeCun, Mahmoud Assran, and Nicolas Ballas.
\newblock Revisiting feature prediction for learning visual representations
  from video.
\newblock {\em Transactions on Machine Learning Research}, 2024, 2024.

\bibitem{Blum2021}
Hermann Blum, Paul-Edouard Sarlin, Juan Nieto, Roland Siegwart, and Cesar
  Cadena.
\newblock The fishyscapes benchmark: Measuring blind spots in semantic
  segmentation.
\newblock {\em International Journal of Computer Vision}, 129(11):3119–3135,
  Sept. 2021.

\bibitem{bogdoll2024anovox}
Daniel Bogdoll, Iramm Hamdard, Lukas~Namgyu Rößler, Felix Geisler, Muhammed
  Bayram, Felix Wang, Jan Imhof, Miguel de Campos, Anushervon Tabarov, Yitian
  Yang, Martin Gontscharow, Hanno Gottschalk, and J.~Marius Zöllner.
\newblock {AnoVox}: A benchmark for multimodal anomaly detection in autonomous
  driving.
\newblock In {\em Computer Vision – {ECCV} 2024 Workshops}, volume 15629 of
  {\em Lecture Notes in Computer Science}, page 206–223. Springer, 2024.

\bibitem{Bogdoll2022}
Daniel Bogdoll, Maximilian Nitsche, and J.~Marius Zöllner.
\newblock Anomaly detection in autonomous driving: A survey.
\newblock In {\em IEEE/CVF Conference on Computer Vision and Pattern
  Recognition Workshops (CVPRW)}, page 4487–4498, 2022.

\bibitem{breitenstein2020systematization}
Jasmin Breitenstein, Jan-Aike Term{\"o}hlen, Daniel Lipinski, and Tim
  Fingscheidt.
\newblock Systematization of corner cases for visual perception in automated
  driving.
\newblock In {\em IEEE Intelligent Vehicles Symposium (IV)}, page 1257–1264,
  2020.

\bibitem{Caesar2020}
Holger Caesar, Varun Bankiti, Alex~H. Lang, Sourabh Vora, Venice~Erin Liong,
  Qiang Xu, Anush Krishnan, Yu Pan, Giancarlo Baldan, and Oscar Beijbom.
\newblock {nuScenes}: A multimodal dataset for autonomous driving.
\newblock In {\em IEEE/CVF Conference on Computer Vision and Pattern
  Recognition (CVPR)}, page 11618–11628. IEEE, June 2020.

\bibitem{char2021segmentme}
Robin Chan, Krzysztof Lis, Svenja Uhlemeyer, Hermann Blum, Sina Honari, Roland
  Siegwart, Pascal Fua, Mathieu Salzmann, and Matthias Rottmann.
\newblock {SegmentMeIfYouCan}: A benchmark for anomaly segmentation.
\newblock In J. Vanschoren and S. Yeung, editors, {\em Advances in Neural
  Information Processing Systems (NeurIPS)}, volume~1, 2021.

\bibitem{Chandola2009}
Varun Chandola, Arindam Banerjee, and Vipin Kumar.
\newblock Anomaly {{Detection}}: {{A Survey}}.
\newblock {\em ACM Computing Surveys}, 41(3):15:1–15:58, July 2009.

\bibitem{chen2017rethinking}
Liang-Chieh Chen, George Papandreou, Florian Schroff, and Hartwig Adam.
\newblock Rethinking atrous convolution for semantic image segmentation.
\newblock {\em arXiv preprint arXiv:1706.05587}, 2017.

\bibitem{cheng2022masked}
Bowen Cheng, Ishan Misra, Alexander~G Schwing, Alexander Kirillov, and Rohit
  Girdhar.
\newblock Masked-attention mask transformer for universal image segmentation.
\newblock In {\em IEEE/CVF Conference on Computer Vision and Pattern
  Recognition (CVPR)}, page 1280–1289. IEEE, 2022.

\bibitem{Cordts2016}
Marius Cordts, Mohamed Omran, Sebastian Ramos, Timo Rehfeld, Markus Enzweiler,
  Rodrigo Benenson, Uwe Franke, Stefan Roth, and Bernt Schiele.
\newblock The cityscapes dataset for semantic urban scene understanding.
\newblock In {\em IEEE/CVF Conference on Computer Vision and Pattern
  Recognition (CVPR)}, page 3213–3223, June 2016.

\bibitem{Davis2006}
Jesse Davis and Mark Goadrich.
\newblock The {{Relationship Between Precision-Recall}} and {{ROC Curves}}.
\newblock In {\em International Conference on Machine Learning (ICML)}, volume
  148, page 233–240, 2006.

\bibitem{Dosovitskiy2017}
Alexey Dosovitskiy, German Ros, Felipe Codevilla, Antonio Lopez, and Vladlen
  Koltun.
\newblock {CARLA}: An open urban driving simulator.
\newblock In {\em Conference on Robot Learning (CoRL)}, volume~78 of {\em
  Proceedings of Machine Learning Research}, page 1–16. PMLR, 2017.

\bibitem{Fawcett2006}
Tom Fawcett.
\newblock Introduction to {{ROC}} analysis.
\newblock {\em Pattern Recognition Letters}, 27:861–874, June 2006.

\bibitem{geiger2013vision}
Andreas Geiger, Philip Lenz, Christoph Stiller, and Raquel Urtasun.
\newblock Vision meets robotics: {The KITTI} dataset.
\newblock {\em The International Journal of Robotics Research},
  32(11):1231–1237, 2013.

\bibitem{Girshick2015}
Ross Girshick.
\newblock Fast r-{CNN}.
\newblock In {\em IEEE/CVF International Conference on Computer Vision (ICCV)},
  page 1440–1448. IEEE Computer Society, 2015.

\bibitem{he2016deep}
Kaiming He, Xiangyu Zhang, Shaoqing Ren, and Jian Sun.
\newblock Deep residual learning for image recognition.
\newblock In {\em IEEE/CVF Conference on Computer Vision and Pattern
  Recognition (CVPR)}, page 770–778, 2016.

\bibitem{Hendrycks2019}
Dan Hendrycks, Steven Basart, Mantas Mazeika, Andy Zou, Joe Kwon, Mohammadreza
  Mostajabi, Jacob Steinhardt, and Dawn Song.
\newblock Scaling out-of-distribution detection for real-world settings.
\newblock In {\em International Conference on Machine Learning (ICML)}, volume
  162 of {\em Proceedings of Machine Learning Research}, page 8759–8773.
  PMLR, 2022.

\bibitem{Huang2018}
Xinyu Huang, Xinjing Cheng, Qichuan Geng, Binbin Cao, Dingfu Zhou, Peng Wang,
  Yuanqing Lin, and Ruigang Yang.
\newblock The {ApolloScape} dataset for autonomous driving.
\newblock In {\em IEEE/CVF Conference on Computer Vision and Pattern
  Recognition Workshops (CVPRW)}, page 1067–1073, June 2018.

\bibitem{Kingma2014Adam}
Diederik~P. Kingma and Jimmy Ba.
\newblock Adam: A method for stochastic optimization.
\newblock In {\em International Conference on Learning Representations (ICLR)},
  2015.

\bibitem{kirchheim2026pytorch}
Konstantin Kirchheim, Theo Langer, and Frank Ortmeier.
\newblock {Pytorch}-ood: A unified {PyTorch} library for out-of-distribution
  detection.
\newblock {\em Journal of Open Source Software}, 11(126):10806, 2026.

\bibitem{kirillov2023segment}
Alexander Kirillov, Eric Mintun, Nikhila Ravi, Hanzi Mao, Chloe Rolland, Laura
  Gustafson, Tete Xiao, Spencer Whitehead, Alexander~C Berg, Wan-Yen Lo, Piotr
  Dollár, and Ross~B. Girshick.
\newblock Segment anything.
\newblock In {\em IEEE/CVF International Conference on Computer Vision (ICCV)},
  page 3992–4003, 2023.

\bibitem{lateef2019survey}
Fahad Lateef and Yassine Ruichek.
\newblock Survey on semantic segmentation using deep learning techniques.
\newblock {\em Neurocomputing}, 338:321–348, 2019.

\bibitem{Lin2015}
Tsung-Yi Lin, Michael Maire, Serge Belongie, James Hays, Pietro Perona, Deva
  Ramanan, Piotr Dollár, and C.~Lawrence Zitnick.
\newblock Microsoft {COCO}: Common objects in context.
\newblock In {\em European Conference on Computer Vision (ECCV)}, volume 8693,
  page 740–755, 2014.

\bibitem{lis2019detecting}
Krzysztof Lis, Krishna Nakka, Pascal Fua, and Mathieu Salzmann.
\newblock Detecting the unexpected via image resynthesis.
\newblock In {\em IEEE/CVF International Conference on Computer Vision (ICCV)},
  page 2152–2161, 2019.

\bibitem{liu2024grounding}
Shilong Liu, Zhaoyang Zeng, Tianhe Ren, Feng Li, Hao Zhang, Jie Yang, Qing
  Jiang, Chunyuan Li, Jianwei Yang, Hang Su, Jun Zhu, and Lei Zhang.
\newblock Grounding {DINO}: Marrying {DINO} with grounded pre-training for
  open-set object detection.
\newblock In {\em European Conference on Computer Vision (ECCV)}, volume 15105,
  page 38–55. Springer, 2024.

\bibitem{liu2018future}
Wen Liu, Weixin Luo, Dongze Lian, and Shenghua Gao.
\newblock Future frame prediction for anomaly detection - a new baseline.
\newblock In {\em IEEE/CVF Conference on Computer Vision and Pattern
  Recognition (CVPR)}, page 6536–6545, 2018.

\bibitem{Lu2013}
Cewu Lu, Jianping Shi, and Jiaya Jia.
\newblock Abnormal event detection at 150 {FPS} in {MATLAB}.
\newblock In {\em IEEE/CVF International Conference on Computer Vision (ICCV)},
  page 2720–2727, Dec. 2013.

\bibitem{Luo2017a}
Weixin Luo, Wen Liu, and Shenghua Gao.
\newblock A revisit of sparse coding based anomaly detection in stacked {RNN}
  framework.
\newblock In {\em IEEE/CVF International Conference on Computer Vision (ICCV)},
  page 341–349, Oct. 2017.

\bibitem{Mahadevan2010}
Vijay Mahadevan, Weixin Li, Viral Bhalodia, and Nuno Vasconcelos.
\newblock Anomaly detection in crowded scenes.
\newblock In {\em IEEE/CVF Conference on Computer Vision and Pattern
  Recognition (CVPR)}, page 1975–1981, June 2010.

\bibitem{nayal2023rba}
Nazir Nayal, Misra Yavuz, Joao~F Henriques, and Fatma Güney.
\newblock {RbA}: Segmenting unknown regions rejected by all.
\newblock In {\em IEEE/CVF International Conference on Computer Vision (ICCV)},
  page 711–722, 2023.

\bibitem{nekrasov2025spotting}
Alexey Nekrasov, Malcolm Burdorf, Stewart Worrall, Bastian Leibe, and
  Julie~Stephany {Berrio Perez}.
\newblock Spotting the unexpected ({STU}): A {3D} {LiDAR} dataset for anomaly
  segmentation in autonomous driving.
\newblock In {\em IEEE/CVF Conference on Computer Vision and Pattern
  Recognition (CVPR)}, page 11875–11885, 2025.

\bibitem{pasios2025carla2real}
Stefanos Pasios and Nikos Nikolaidis.
\newblock {CARLA2Real}: A tool for reducing the {Sim2real} appearance gap in
  {CARLA} simulator.
\newblock {\em IEEE Transactions on Intelligent Transportation Systems},
  26(11):18747–18761, 2025.

\bibitem{Pinggera2016}
Peter Pinggera, Sebastian Ramos, Stefan Gehrig, Uwe Franke, Carsten Rother, and
  Rudolf Mester.
\newblock Lost and found: Detecting small road hazards for self-driving
  vehicles.
\newblock In {\em IEEE/RSJ International Conference on Intelligent Robots and
  Systems (IROS)}, page 1099–1106, 2016.

\bibitem{ronneberger2015u}
Olaf Ronneberger, Philipp Fischer, and Thomas Brox.
\newblock U-net: Convolutional networks for biomedical image segmentation.
\newblock In {\em International Conference on Medical Image Computing and
  Computer-Assisted Intervention (MICCAI)}, volume 9351, page 234–241.
  Springer, 2015.

\bibitem{Sultani2018}
Waqas Sultani, Chen Chen, and Mubarak Shah.
\newblock Real-world anomaly detection in surveillance videos.
\newblock In {\em IEEE/CVF Conference on Computer Vision and Pattern
  Recognition (CVPR)}, page 6479–6488, June 2018.

\bibitem{Sun2020}
Pei Sun, Henrik Kretzschmar, Xerxes Dotiwalla, Aurelien Chouard, Vijaysai
  Patnaik, Paul Tsui, James Guo, Yin Zhou, Yuning Chai, Benjamin Caine, Vijay
  Vasudevan, Wei Han, Jiquan Ngiam, Hang Zhao, Aleksei Timofeev, Scott
  Ettinger, Maxim Krivokon, Amy Gao, Aditya Joshi, Yu Zhang, Jonathon Shlens,
  Zhifeng Chen, and Dragomir Anguelov.
\newblock Scalability in perception for autonomous driving: Waymo open dataset.
\newblock In {\em IEEE/CVF Conference on Computer Vision and Pattern
  Recognition (CVPR)}, page 2443–2451. IEEE, June 2020.

\bibitem{tian2024latency}
Beiwen Tian, Huan-ang Gao, Leiyao Cui, Yupeng Zheng, Lan Luo, Baofeng Wang,
  Rong Zhi, Guyue Zhou, and Hao Zhao.
\newblock Latency-aware road anomaly segmentation in videos: A photorealistic
  dataset and new metrics.
\newblock {\em arXiv preprint arXiv:2401.04942}, 2024.

\bibitem{yang2021generalized}
Jingkang Yang, Kaiyang Zhou, Yixuan Li, and Ziwei Liu.
\newblock Generalized out-of-distribution detection: A survey.
\newblock {\em International Journal of Computer Vision}, 132(12):5635–5662,
  2024.

\bibitem{yilmaz2024mask4former}
Kadir Yilmaz, Jonas Schult, Alexey Nekrasov, and Bastian Leibe.
\newblock {Mask4Former}: Mask transformer for {4D} panoptic segmentation.
\newblock In {\em IEEE International Conference on Robotics and Automation
  (ICRA)}, page 9418–9425. IEEE, 2024.

\end{thebibliography}
}

\clearpage
\setcounter{section}{0}
\setcounter{figure}{0}
\setcounter{table}{0}
\renewcommand{\thesection}{S\arabic{section}}
\renewcommand{\theHsection}{S\arabic{section}}
\renewcommand{\thefigure}{S\arabic{figure}}
\renewcommand{\theHfigure}{S\arabic{figure}}
\renewcommand{\thetable}{S\arabic{table}}
\renewcommand{\theHtable}{S\arabic{table}}
\twocolumn[\begin{center}{\Large\bf CarlAnomaly: A Large-Scale Multimodal Anomaly Detection Benchmark\\ for Autonomous Driving\\[4pt]\large Supplementary Material\par}\vspace{2em}\end{center}]
\section{Quality Assurance}
\label{sec:quality-assurance}

All candidate scenarios are generated automatically by our CARLA-based simulation framework, including anomaly events and their associated labels. Because generated anomalies may be occluded, insufficiently visible, or affected by simulator artifacts, every scenario subsequently undergoes human review.

Two of the authors review each candidate, inspecting the complete scenario, including the front-camera video, segmentation outputs, anomaly annotations, and selected sensor readings, and rate it as \emph{Poor}, \emph{Fair}, or \emph{Good} according to the visibility and plausibility of the intended event and the consistency of its automatically generated annotations. A scenario is released only if both reviewers independently rate it \emph{Good}.

\begin{figure*}[t]
    \centering
    \includegraphics[width=\linewidth]{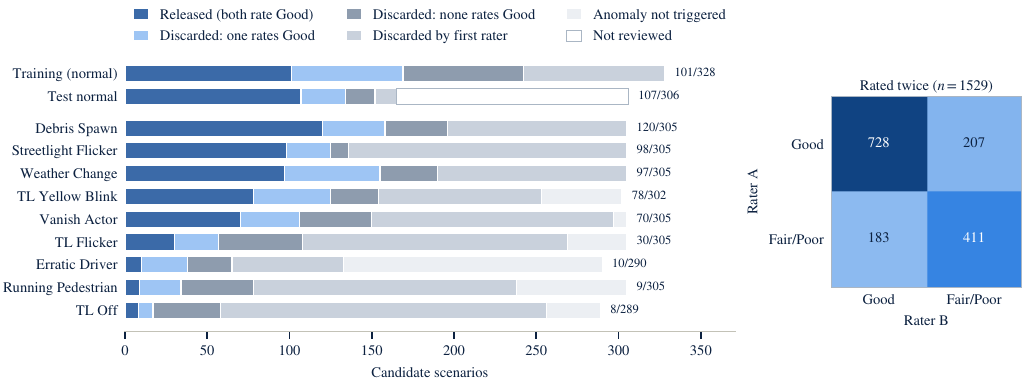}
    \caption{Outcome of the scenario review. Left: generated candidate scenarios per category by review outcome; numbers give released and generated scenarios. Right: \emph{Good} versus \emph{Fair}/\emph{Poor} ratings of the 1,529 scenarios rated by both reviewers.}
    \label{fig:annotation}
\end{figure*}

\Cref{fig:annotation} summarizes the review. Of 3,345 generated candidates, 350 anomalous candidates in which the anomaly did not occur were discarded automatically, and 141 normal candidates were not reviewed. Of the remaining 2,854, 1,325 were discarded by the first reviewer and 1,529 were rated by both, of which 728 were rated \emph{Good} by both and released. Since release depends only on whether a scenario is rated \emph{Good}, we report agreement on this decision: the reviewers agree in 74.5\% of the scenarios rated by both (Cohen's $\kappa=0.47$). Because release requires two \emph{Good} ratings, disagreements can only remove scenarios, never admit them. Acceptance rates range from about 3\% for turned-off traffic lights, running pedestrians, and erratic drivers to 39\% for debris.

For normal scenarios, reviewers verify that no obvious anomalous behavior is present. For anomalous scenarios, they verify that the intended event occurs and is sufficiently visible in the front camera, and that the generated labels and masks are plausible. Temporal anomaly boundaries are obtained directly from simulator state and event logic rather than manually annotated.

The front-camera visibility criterion enables direct evaluation with image-only methods, while the synchronized multimodal recordings remain available for methods using additional cameras or sensor modalities.

\section{Town Coverage}
\label{sec:town-coverage}

\begin{figure*}[t]
    \centering
    \includegraphics[width=\linewidth]{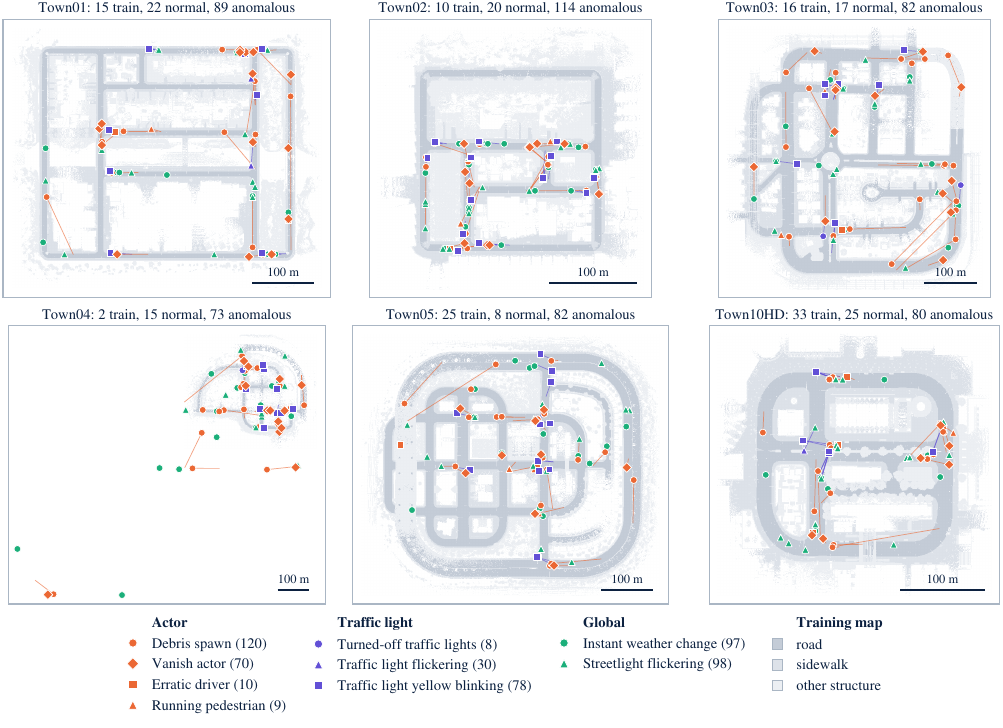}
    \caption{Training coverage and anomaly locations per town. Gray cells were observed by the training LiDAR (road, sidewalk, other structure). Markers show anomaly positions, colored by family and shaped by type; thin lines connect localized anomalies to the ego position at onset. Global anomalies and anomalies that could not be localized are placed at the ego position at onset. Panel titles give the number of training, normal test, and anomalous test scenarios.}
    \label{fig:town-maps}
\end{figure*}

\Cref{fig:town-maps} shows, for each of the six CARLA towns, the area observed by the training split, aggregated from the semantic LiDAR scans of all training scenarios, together with the location of every anomalous test scenario.
All towns used for testing are covered by the training split, and anomalies are spread across the road networks.
Town04 contains only two training scenarios, so its training coverage is limited to part of the town, and 46\% of its test timesteps lie more than 10\,m from any training route; excluding Town04 changes timestep-level AUROC by at most 1.1 points and leaves the ranking of the baselines unchanged.

\section{Baseline Diagnostics}
\label{sec:appendix-results}

\paragraph{Input Resolution.}
Downsampling the ground-truth masks to the $960\times540$ input resolution and upsampling them again, as done for evaluation, yields a pixel-level AP of 99.99\%, so the low sample-level AP of the baselines is not caused by the reduced resolution itself.

\paragraph{Late Fusion.}
\Cref{tab:fusion-ablation} ablates the late-fusion baseline. Leaving out V-JEPA~2 or the weather detector lowers timestep- and scenario-level AUROC by 4.3 to 6.6 points, whereas leaving out Mask2Former changes them by at most 0.3 points. The gain of late fusion thus stems mainly from combining V-JEPA~2 and the weather detector, which respond to different anomaly types. Replacing the maximum with the sum or a probabilistic OR changes timestep-level AUROC by at most 1.4 points and scenario-level AUROC by at most 2.1 points, so the results do not hinge on the fusion rule.

\begin{table}[t]
    \centering
    \caption{Late-fusion ablation: single detectors, leave-one-out subsets fused by the maximum, and alternative fusion rules over all four detectors. For sum and probabilistic OR ($1-\prod_i(1-s_i)$), each detector's normalized score is clipped to $[0,1]$. AUROC and AP in percent; \textbf{bold} marks the best value per column. Single-detector rows use the normalized, clipped scores that enter the fusion and, at the scenario level, the 95th percentile over timesteps for Mask2Former-RbA and V-JEPA~2, so they differ from \cref{tab:results-pooled}. Timesteps that V-JEPA~2 does not score (\cref{sec:baselines}) enter the fusion with score 0; they are rarely anomalous, which raises V-JEPA~2's timestep-level AUROC from 62.4\% on its scored timesteps to the value shown. Restricted to V-JEPA~2's scored timesteps, late fusion reaches a timestep-level AUROC of 69.1\%.}
    \label{tab:fusion-ablation}
    \resizebox{\columnwidth}{!}{%
    \begin{tabular}{lcccc}
        \toprule
        & \multicolumn{2}{c}{\textbf{Timestep-Level}} & \multicolumn{2}{c}{\textbf{Scenario-Level}} \\
        \cmidrule(lr){2-3} \cmidrule(lr){4-5}
        \textbf{Detectors} & AUROC & AP & AUROC & AP \\
        \midrule
        \multicolumn{5}{l}{\emph{Single detector}} \\
        \quad Mask2Former-RbA & 58.7 & 16.0 & 54.0 & 85.5 \\
        \quad V-JEPA~2 & 65.2 & 18.9 & 59.8 & 87.5 \\
        \quad Weather & 54.8 & 13.4 & 59.1 & 87.2 \\
        \quad Collision & 50.3 & 11.0 & 53.4 & 84.1 \\
        \midrule
        \multicolumn{5}{l}{\emph{Leave one out (max)}} \\
        \quad without Mask2Former-RbA & 69.3 & 22.5 & 68.8 & \textbf{91.6} \\
        \quad without V-JEPA~2 & 63.2 & 20.1 & 64.1 & 90.6 \\
        \quad without Weather & 65.3 & 20.4 & 62.4 & 88.9 \\
        \quad without Collision & 69.5 & 23.2 & 66.5 & 90.9 \\
        \midrule
        \multicolumn{5}{l}{\emph{All detectors}} \\
        \quad Maximum (Late Fusion) & 69.6 & 23.4 & \textbf{69.0} & \textbf{91.6} \\
        \quad Sum & 70.3 & \textbf{24.7} & 68.4 & 91.4 \\
        \quad Probabilistic OR & \textbf{71.0} & 23.6 & 66.9 & 89.4 \\
        \bottomrule
    \end{tabular}}
\end{table}

\begin{figure}
    \centering
    \includegraphics[width=\linewidth]{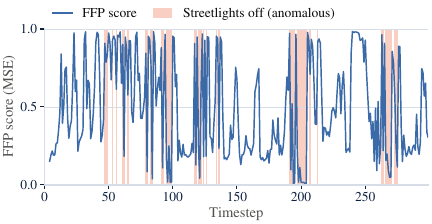}
 \caption{FFP outlier score (MSE) for an example scenario with flickering streetlights. Shaded regions mark the anomalous timesteps, during which the streetlights are switched off.}
    \label{fig:ffp-outlier-score}
\end{figure}

\begin{figure*}
    \centering
    \includegraphics[width=\linewidth]{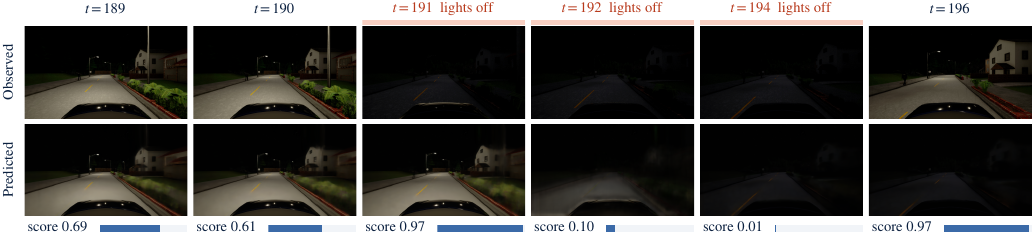}
    \caption{Observed and FFP-predicted front-camera frames around a streetlight switch-off in the scenario of \cref{fig:ffp-outlier-score}, with each frame's outlier score (MSE). Orange bars mark anomalous timesteps. The switch-off at $t=191$ yields a high score, but the following dark frames are predicted well and receive very low scores.}
    \label{fig:ffp-outlier-score-sequence}
\end{figure*}

\paragraph{Streetlight Flickering.}
FFP performs poorly at the timestep level for streetlight-flickering anomalies, while achieving substantially better performance after scenario-level aggregation. \Cref{fig:ffp-outlier-score} illustrates this behavior for an example scenario, and \cref{fig:ffp-outlier-score-sequence} shows the corresponding observations and predictions. Timesteps during which the streetlights are switched off are labeled anomalous.

When the illumination changes abruptly, the predicted frame still resembles the preceding illuminated scene, producing a large prediction error. After a few frames, however, FFP adapts to the darker appearance and predicts it with low error, even though the corresponding timesteps remain anomalous. The detector therefore responds primarily to the \emph{transition} in illumination rather than to the anomalous illumination state itself. Switching the lights back on produces an even larger error, but these frames show normal illumination and are labeled normal; counting them as anomalous would raise FFP's timestep-level AUROC on this type from 59.4\% to 69.9\%. Consequently, timestep-level detection is unreliable, whereas maximum aggregation preserves these brief prediction-error peaks and yields substantially better scenario-level detection.

\begin{figure*}
    \centering
    \includegraphics[width=\linewidth]{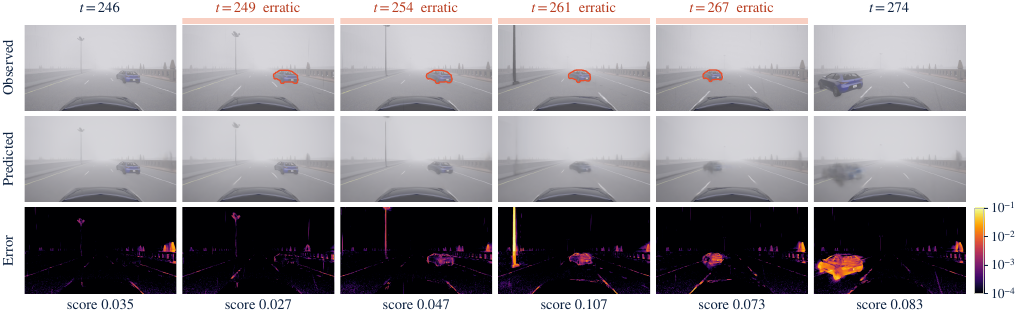}
    \caption{Observed and FFP-predicted front-camera frames, per-pixel squared prediction error (log scale), and outlier score (MSE) for a scenario with an erratic driver causing a crash. Orange bars mark anomalous timesteps, and an orange outline marks the erratic vehicle; the crashed vehicle at $t=274$ is labeled normal (\cref{sec:anomaly-annotations}). The vehicle produces elevated errors, but large prediction errors also occur for static scene elements such as streetlight poles.}
    \label{fig:ffp-outlier-score-sequence-steer}
\end{figure*}

\paragraph{Erratic Driver.}
\Cref{fig:ffp-outlier-score-sequence-steer} shows observed front-camera images, FFP predictions, and pixel-wise outlier scores for an example scenario containing an erratic driver. The largest prediction error is assigned to a streetlight pole whose position is predicted inaccurately. However, the anomalously moving vehicle also receives elevated outlier scores, indicating that FFP can capture aspects of the abnormal motion pattern in this scenario. At the same time, the strong response to static background structures illustrates that prediction error is not necessarily specific to the anomalous object.

\begin{figure*}
    \centering
    \includegraphics[width=\linewidth]{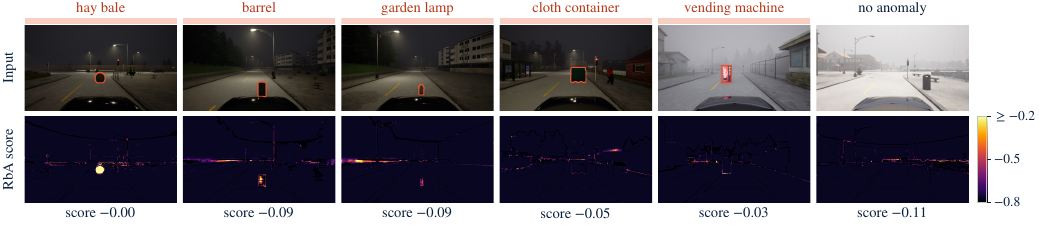}
    \caption{Mask2Former-RbA~\cite{nayal2023rba} pixel outlier scores for front-camera frames with spawned debris (outlined in orange) and one anomaly-free frame, with each frame's outlier score (maximum over pixels). Pixels in the interior of spawned objects often receive low outlier scores, as they are confidently assigned to a known class. Nevertheless, most objects contain some high-scoring pixels, which the frame-level maximum picks up.}
    \label{fig:rba-debris}
\end{figure*}

\paragraph{Debris Spawn.}
\Cref{fig:rba-debris} illustrates the behavior of Mask2Former with RbA on debris-spawn scenarios. Pixels in the interior of spawned objects often receive low outlier scores, since they are confidently assigned to a known class, while ordinary object boundaries and the horizon receive comparatively high scores in every frame. Debris is therefore poorly separated at the pixel level. Most spawned objects nevertheless contain some high-scoring pixels, and a frame-level maximum needs only a few of them, which explains the stronger sensor- and scenario-level performance despite weak pixel-level localization.

\begin{table*}[t]
    \centering
    \caption{Sample-level performance per anomaly type: each column evaluates one type's scenarios together with all normal scenarios; \emph{All} is the pooled result of \cref{tab:results-pooled}. AUROC, AP, and FPR95 in percent; \textbf{bold} marks the best method per column. AP and FPR95 depend on the prevalence of each type and are not comparable across columns.}
    \label{tab:results-sample}
    \resizebox{0.75\textwidth}{!}{%
    \begin{tabular}{llccccccc}
        \toprule
        \textbf{Method} & \textbf{Metric} & TL-Off & Debris & TL-Flk & TL-Yel & Driver & Pedest. & \textbf{All} \\
        \midrule
        \multirow{3}{*}{RGB DeepLabv3~\cite{chen2017rethinking} (MaxLogit)} & AUROC & \textbf{81.8} & \textbf{91.2} & \textbf{73.1} & \textbf{74.8} & 26.9 & 84.8 & \textbf{79.1} \\
         & AP & \textbf{0.1} & 0.9 & 0.0 & \textbf{0.0} & 0.1 & 0.1 & 0.2 \\
         & FPR95 & \textbf{71.4} & \textbf{34.4} & \textbf{92.3} & \textbf{90.5} & 97.3 & \textbf{56.9} & \textbf{91.4} \\
        \cmidrule(l){1-9}
        \multirow{3}{*}{RGB Mask2Former~\cite{cheng2022masked} (RbA)} & AUROC & 18.4 & 45.9 & 23.3 & 20.5 & 48.6 & 24.0 & 42.4 \\
         & AP & 0.0 & \textbf{7.4} & 0.0 & \textbf{0.0} & 0.2 & 0.0 & \textbf{2.4} \\
         & FPR95 & 99.6 & 99.8 & 99.7 & 99.7 & \textbf{91.3} & 99.4 & 99.7 \\
        \cmidrule(l){1-9}
        \multirow{3}{*}{LiDAR Mask4Former~\cite{yilmaz2024mask4former} (MaxLogit)} & AUROC & 36.7 & 65.3 & 40.5 & 38.1 & 32.9 & 28.3 & 56.6 \\
         & AP & 0.0 & 0.1 & 0.0 & \textbf{0.0} & 0.1 & 0.0 & 0.0 \\
         & FPR95 & 99.9 & 99.6 & 99.7 & 99.4 & 99.7 & 99.9 & 99.6 \\
        \cmidrule(l){1-9}
        \multirow{3}{*}{RGB Frame Prediction~\cite{liu2018future} (MSE)} & AUROC & 59.2 & 76.0 & 70.3 & 62.9 & \textbf{75.3} & \textbf{92.9} & 73.6 \\
         & AP & \textbf{0.1} & 0.9 & \textbf{0.1} & \textbf{0.0} & \textbf{1.0} & \textbf{1.0} & 0.1 \\
         & FPR95 & 99.6 & 99.9 & 99.9 & 99.9 & 99.9 & 99.9 & 99.9 \\
        \bottomrule
    \end{tabular}}
\end{table*}

\begin{table*}[t]
    \centering
    \caption{Sensor-level performance per anomaly type: each column evaluates one type's scenarios together with all normal scenarios; \emph{All} is the pooled result of \cref{tab:results-pooled}. AUROC, AP, and FPR95 in percent; \textbf{bold} marks the best method per column. AP and FPR95 depend on the prevalence of each type and are not comparable across columns.}
    \label{tab:results-sensor}
    \resizebox{0.75\textwidth}{!}{%
    \begin{tabular}{llccccccc}
        \toprule
        \textbf{Method} & \textbf{Metric} & TL-Off & Debris & TL-Flk & TL-Yel & Driver & Pedest. & \textbf{All} \\
        \midrule
        \multirow{3}{*}{RGB DeepLabv3~\cite{chen2017rethinking} (MaxLogit)} & AUROC & 45.3 & 47.9 & 53.2 & 42.8 & 52.7 & 44.9 & 48.9 \\
         & AP & 1.2 & 7.9 & 2.9 & 2.5 & 0.6 & 1.8 & 5.0 \\
         & FPR95 & 99.1 & 95.4 & 94.4 & 96.0 & 99.9 & 97.0 & 94.5 \\
        \cmidrule(l){1-9}
        \multirow{3}{*}{RGB Mask2Former~\cite{cheng2022masked} (RbA)} & AUROC & 58.5 & \textbf{70.8} & 51.2 & 55.7 & 49.1 & \textbf{57.3} & \textbf{64.4} \\
         & AP & 1.6 & \textbf{32.9} & 3.2 & 3.9 & 0.5 & \textbf{2.5} & \textbf{17.7} \\
         & FPR95 & \textbf{83.9} & \textbf{87.9} & 92.3 & 91.7 & 88.3 & \textbf{89.9} & \textbf{89.2} \\
        \cmidrule(l){1-9}
        \multirow{3}{*}{LiDAR Mask4Former~\cite{yilmaz2024mask4former} (MaxLogit)} & AUROC & 31.5 & 47.0 & 56.3 & 49.3 & 51.9 & 36.4 & 48.4 \\
         & AP & 1.0 & 7.5 & \textbf{4.9} & 3.0 & 1.2 & 1.9 & 5.1 \\
         & FPR95 & 95.7 & 96.2 & 90.2 & 94.6 & 84.6 & 98.1 & 95.3 \\
        \cmidrule(l){1-9}
        \multirow{3}{*}{RGB Frame Prediction~\cite{liu2018future} (MSE)} & AUROC & 50.1 & 50.0 & 56.1 & 56.0 & 54.5 & 40.8 & 49.9 \\
         & AP & 1.4 & 8.3 & 2.9 & 3.5 & 0.6 & 1.6 & 5.0 \\
         & FPR95 & 94.1 & 94.6 & 90.0 & 92.2 & 85.4 & 95.7 & 94.2 \\
        \cmidrule(l){1-9}
        \multirow{3}{*}{RGB V-JEPA 2~\cite{assran2025v} (L2)} & AUROC & \textbf{63.2} & 57.2 & \textbf{59.3} & \textbf{59.9} & \textbf{71.6} & 50.1 & 56.0 \\
         & AP & \textbf{2.2} & 12.6 & 3.8 & \textbf{4.8} & \textbf{2.2} & 2.2 & 6.4 \\
         & FPR95 & 89.1 & 92.8 & \textbf{89.6} & \textbf{91.2} & \textbf{78.7} & 97.9 & 92.6 \\
        \bottomrule
    \end{tabular}}
\end{table*}

\begin{table*}[t]
    \centering
    \caption{Timestep-level performance per anomaly type: each column evaluates one type's scenarios together with all normal scenarios; \emph{All} is the pooled result of \cref{tab:results-pooled}. AUROC, AP, and FPR95 in percent; \textbf{bold} marks the best method per column. AP and FPR95 depend on the prevalence of each type and are not comparable across columns.}
    \label{tab:results-observation}
    \resizebox{\textwidth}{!}{%
    \begin{tabular}{llcccccccccc}
        \toprule
        \textbf{Method} & \textbf{Metric} & TL-Off & Debris & SL-Flk & Vanish & Weather & TL-Flk & TL-Yel & Driver & Pedest. & \textbf{All} \\
        \midrule
        \multirow{3}{*}{RGB DeepLabv3~\cite{chen2017rethinking} (MaxLogit)} & AUROC & 45.3 & 47.9 & 22.0 & 51.4 & 49.0 & 53.2 & 42.8 & 52.7 & 42.2 & 42.4 \\
         & AP & 1.2 & 7.9 & 4.5 & 0.3 & 7.6 & 2.9 & 2.5 & 0.6 & 2.2 & 8.9 \\
         & FPR95 & 99.1 & 95.5 & 99.8 & 91.7 & 94.4 & 94.4 & 96.0 & 99.9 & 95.8 & 98.7 \\
        \cmidrule(l){1-12}
        \multirow{3}{*}{RGB Mask2Former~\cite{cheng2022masked} (RbA)} & AUROC & 58.5 & \textbf{70.6} & 53.4 & 52.0 & 52.7 & 51.2 & 55.7 & 49.1 & 56.1 & 58.8 \\
         & AP & 1.6 & \textbf{32.8} & 8.5 & 0.3 & 8.7 & 3.2 & 3.9 & 0.5 & \textbf{3.3} & 18.6 \\
         & FPR95 & 83.9 & 88.0 & 93.9 & 92.7 & 94.0 & 92.3 & 91.7 & 88.3 & 90.3 & 92.3 \\
        \cmidrule(l){1-12}
        \multirow{3}{*}{LiDAR Mask4Former~\cite{yilmaz2024mask4former} (MaxLogit)} & AUROC & 31.5 & 47.3 & 47.3 & 47.9 & 48.0 & 56.3 & 49.3 & 51.9 & 37.1 & 48.8 \\
         & AP & 1.0 & 7.7 & 7.0 & 0.2 & 7.5 & 4.9 & 3.0 & 1.2 & 1.9 & 10.1 \\
         & FPR95 & 95.7 & 96.2 & 96.0 & 95.6 & 95.4 & 90.2 & 94.6 & 84.6 & 98.0 & 95.1 \\
        \cmidrule(l){1-12}
        \multirow{3}{*}{RGB Frame Prediction~\cite{liu2018future} (MSE)} & AUROC & 50.1 & 50.1 & 59.4 & 60.5 & 38.2 & 56.1 & 56.0 & 54.5 & 38.4 & 49.8 \\
         & AP & 1.4 & 8.4 & 13.9 & 0.4 & 5.9 & 2.9 & 3.5 & 0.6 & 2.1 & 11.4 \\
         & FPR95 & 94.1 & 94.6 & 96.7 & \textbf{89.5} & 97.5 & 90.0 & 92.2 & 85.4 & 97.7 & 95.7 \\
        \cmidrule(l){1-12}
        \multirow{3}{*}{RGB V-JEPA 2~\cite{assran2025v} (L2)} & AUROC & 63.2 & 57.1 & \textbf{82.1} & \textbf{61.6} & 54.5 & \textbf{59.3} & 59.9 & \textbf{71.6} & 49.5 & 62.4 \\
         & AP & 2.2 & 12.8 & \textbf{35.6} & \textbf{2.2} & 10.4 & 3.8 & \textbf{4.8} & \textbf{2.2} & 3.0 & 21.8 \\
         & FPR95 & 89.1 & 92.9 & \textbf{68.7} & 94.3 & 94.5 & 89.6 & 91.2 & \textbf{78.7} & 97.9 & 91.9 \\
        \cmidrule(l){1-12}
        \multirow{3}{*}{Late Fusion} & AUROC & \textbf{64.3} & 70.2 & 76.3 & 58.6 & \textbf{73.1} & 56.7 & \textbf{60.0} & 64.0 & \textbf{57.2} & \textbf{69.6} \\
         & AP & \textbf{3.6} & 20.4 & 24.1 & 0.4 & \textbf{24.2} & \textbf{5.6} & 4.3 & 1.1 & 3.2 & \textbf{23.4} \\
         & FPR95 & \textbf{71.4} & \textbf{87.2} & 82.3 & 93.9 & \textbf{87.4} & \textbf{86.3} & \textbf{86.5} & 82.2 & \textbf{88.5} & \textbf{86.6} \\
        \bottomrule
    \end{tabular}}
\end{table*}

\begin{table*}[t]
    \centering
    \caption{Scenario-level performance per anomaly type: each column evaluates one type's scenarios together with all normal scenarios; \emph{All} is the pooled result of \cref{tab:results-pooled}. AUROC, AP, and FPR95 in percent; \textbf{bold} marks the best method per column. AP and FPR95 depend on the prevalence of each type and are not comparable across columns.}
    \label{tab:results-scenario}
    \resizebox{\textwidth}{!}{%
    \begin{tabular}{llcccccccccc}
        \toprule
        \textbf{Method} & \textbf{Metric} & TL-Off & Debris & SL-Flk & Vanish & Weather & TL-Flk & TL-Yel & Driver & Pedest. & \textbf{All} \\
        \midrule
        \multirow{3}{*}{RGB DeepLabv3~\cite{chen2017rethinking} (MaxLogit)} & AUROC & \textbf{62.5} & 46.9 & 36.3 & \textbf{52.7} & 55.2 & \textbf{65.6} & 47.1 & 52.1 & 55.7 & 48.8 \\
         & AP & \textbf{13.6} & 51.6 & 39.6 & 40.2 & 52.1 & 29.4 & 41.5 & 9.4 & 12.4 & 82.3 \\
         & FPR95 & 86.0 & 95.3 & 96.3 & \textbf{87.9} & 87.9 & \textbf{76.6} & 98.1 & 90.7 & 90.7 & 91.6 \\
        \cmidrule(l){1-12}
        \multirow{3}{*}{RGB Mask2Former~\cite{cheng2022masked} (RbA)} & AUROC & 52.9 & \textbf{87.5} & 47.7 & 50.2 & 51.1 & 42.8 & 53.0 & 47.8 & 44.0 & 58.4 \\
         & AP & 7.8 & \textbf{91.4} & 46.6 & 42.1 & 51.0 & 20.6 & \textbf{50.7} & 14.3 & 7.5 & 88.7 \\
         & FPR95 & \textbf{79.4} & \textbf{67.3} & 93.5 & 97.2 & 91.6 & 95.3 & 93.5 & 99.1 & 97.2 & 93.5 \\
        \cmidrule(l){1-12}
        \multirow{3}{*}{LiDAR Mask4Former~\cite{yilmaz2024mask4former} (MaxLogit)} & AUROC & 42.8 & 42.4 & 44.1 & 49.3 & 46.9 & 57.4 & 47.6 & 48.5 & 41.5 & 46.2 \\
         & AP & 7.4 & 48.4 & 42.7 & 41.8 & 49.4 & \textbf{35.1} & 42.6 & \textbf{20.3} & 8.1 & 82.2 \\
         & FPR95 & 92.5 & 92.5 & 98.1 & 93.5 & 97.2 & 89.7 & 92.5 & 89.7 & \textbf{83.2} & 92.5 \\
        \cmidrule(l){1-12}
        \multirow{3}{*}{RGB Frame Prediction~\cite{liu2018future} (MSE)} & AUROC & 53.3 & 52.8 & 88.0 & 52.3 & 49.4 & 57.6 & \textbf{53.7} & 47.4 & 47.2 & 59.0 \\
         & AP & 10.3 & 57.1 & 83.1 & \textbf{47.1} & 47.3 & 26.3 & 46.1 & 9.2 & 8.9 & 87.5 \\
         & FPR95 & 94.4 & 95.3 & 54.2 & 97.2 & 87.9 & 86.0 & \textbf{90.7} & 99.1 & 98.1 & 90.7 \\
        \cmidrule(l){1-12}
        \multirow{3}{*}{RGB V-JEPA 2~\cite{assran2025v} (L2)} & AUROC & 45.7 & 69.9 & \textbf{99.8} & 52.4 & 57.3 & 51.2 & 50.0 & \textbf{63.3} & 49.9 & 65.9 \\
         & AP & 7.4 & 74.5 & \textbf{99.8} & 44.2 & 56.2 & 22.5 & 44.6 & 16.8 & \textbf{13.2} & 91.3 \\
         & FPR95 & 92.5 & 82.2 & \textbf{0.0} & 88.8 & 92.5 & 89.7 & 96.3 & \textbf{73.8} & 98.1 & \textbf{88.8} \\
        \cmidrule(l){1-12}
        \multirow{3}{*}{Late Fusion} & AUROC & 40.2 & 71.1 & 79.3 & 48.1 & \textbf{99.8} & 48.4 & 49.4 & 36.6 & \textbf{59.0} & \textbf{69.0} \\
         & AP & 6.4 & 70.6 & 70.4 & 40.2 & \textbf{99.8} & 27.4 & 44.3 & 7.5 & 11.8 & \textbf{91.6} \\
         & FPR95 & 86.0 & 88.8 & 32.7 & 96.3 & \textbf{0.9} & 97.2 & 98.1 & 98.1 & 93.5 & 93.5 \\
        \bottomrule
    \end{tabular}}
\end{table*}

\begin{table*}[t]
    \centering
    \caption{Time to detection per anomaly type at $\alpha = 1\%$ (see \cref{tab:ttd-results}): share of scenarios detected after the anomaly starts, and mean delay in seconds with non-detections counted until the end of the scenario.}
    \label{tab:ttd-by-type}
    \resizebox{\textwidth}{!}{%
    \begin{tabular}{llccccccccc}
        \toprule
        \textbf{Method} & & TL-Off & Debris & SL-Flk & Vanish & Weather & TL-Flk & TL-Yel & Driver & Pedest. \\
        \midrule
        \multirow{2}{*}{RGB V-JEPA 2~\cite{assran2025v} (L2)} & Det. (\%) & 0 & 19 & \textbf{99} & 4 & 7 & 0 & 1 & 0 & \textbf{11} \\
         & TTD (s) & 11.8 & 23.3 & 2.2 & 17.6 & 13.1 & 13.6 & 15.1 & 12.8 & 27.9 \\
        \cmidrule(l){1-11}
        \multirow{2}{*}{Late Fusion} & Det. (\%) & 0 & 3 & 2 & 1 & \textbf{97} & 3 & 3 & 0 & 0 \\
         & TTD (s) & 11.8 & 25.6 & 26.9 & 17.9 & 3.5 & 13.3 & 15.2 & 12.8 & 28.1 \\
        \cmidrule(l){1-11}
        \multirow{2}{*}{RGB Mask2Former~\cite{cheng2022masked} (RbA)} & Det. (\%) & 0 & \textbf{62} & 2 & 3 & 2 & 3 & \textbf{4} & \textbf{10} & 0 \\
         & TTD (s) & 11.8 & 13.8 & 26.6 & 17.8 & 13.8 & 13.3 & 15.0 & 12.1 & 28.1 \\
        \cmidrule(l){1-11}
        \multirow{2}{*}{RGB Frame Prediction~\cite{liu2018future} (MSE)} & Det. (\%) & 0 & 4 & 7 & \textbf{7} & 3 & 0 & 1 & 0 & 0 \\
         & TTD (s) & 11.8 & 25.4 & 26.3 & 17.6 & 13.8 & 13.6 & 15.2 & 12.8 & 28.1 \\
        \cmidrule(l){1-11}
        \multirow{2}{*}{LiDAR Mask4Former~\cite{yilmaz2024mask4former} (MaxLogit)} & Det. (\%) & 0 & 1 & 0 & 0 & 3 & \textbf{7} & 1 & \textbf{10} & 0 \\
         & TTD (s) & 11.8 & 26.0 & 27.1 & 18.1 & 13.7 & 13.0 & 15.2 & 12.5 & 28.1 \\
        \cmidrule(l){1-11}
        \multirow{2}{*}{RGB DeepLabv3~\cite{chen2017rethinking} (MaxLogit)} & Det. (\%) & 0 & 2 & 0 & 0 & 0 & 0 & 1 & 0 & 0 \\
         & TTD (s) & 11.8 & 25.7 & 27.1 & 18.1 & 14.0 & 13.6 & 15.2 & 12.8 & 28.1 \\
        \midrule
        \multirow{2}{*}{Random} & Det. (\%) & 1 & 2 & 2 & 1 & 1 & 1 & 1 & 1 & 3 \\
         & TTD (s) & 11.7 & 25.8 & 26.9 & 18.0 & 13.9 & 13.5 & 15.3 & 12.6 & 27.7 \\
        \bottomrule
    \end{tabular}}
\end{table*}

\begin{figure*}
    \centering
    \includegraphics[width=\linewidth]{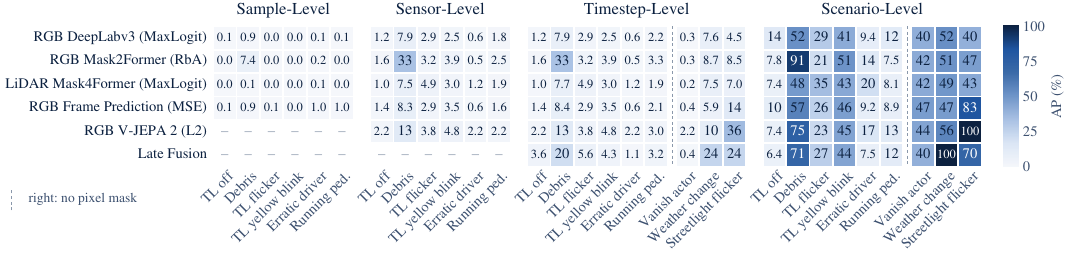}
    \caption{AP (step-wise average precision) in percent per anomaly type and evaluation tier, as in \cref{tab:results-sample,tab:results-sensor,tab:results-observation,tab:results-scenario}; darker is better. Each column pools one type's anomalous scenarios with all normal ones, so the chance level equals that type's share of anomalous samples and differs between columns.}
    \label{fig:aupr-by-tier}
\end{figure*}

\begin{figure*}
    \centering
    \includegraphics[width=\linewidth]{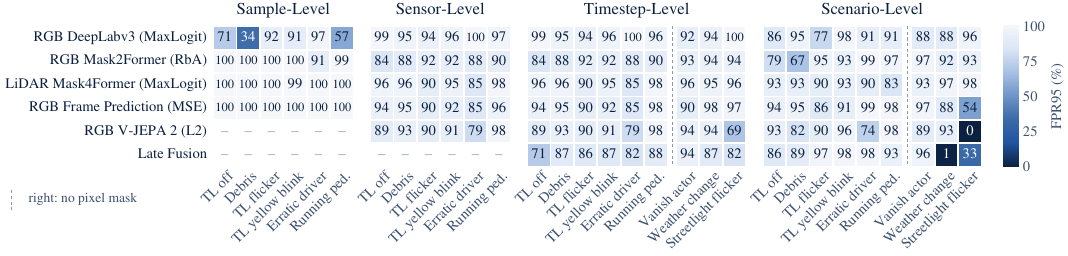}
    \caption{FPR95 in percent per anomaly type and evaluation tier; lower (darker) is better, and random scoring yields 95.}
    \label{fig:fpr-by-tier}
\end{figure*}

\section{Dataset Release}
\label{sec:appendix-dataset-release}

\subsection{Availability and License}

The complete \carlanomaly benchmark comprises approximately 1.3~TB of data and is publicly available through the benchmark website.\footnote{\url{https://www.carlanomaly.de}} The dataset is distributed under the CC BY 4.0 license; the accompanying software and released models are distributed under the MIT license. We additionally provide utilities for downloading and accessing the dataset, evaluation scripts implementing the benchmark protocol, and the software used to generate the CARLA scenarios. A public leaderboard will be maintained on the benchmark website; we currently do not require submission to a centralized evaluation server. The directory structure and file formats are documented on the benchmark website.

\subsection{Data Formats}

Each scenario contains synchronized recordings of all modalities. For each of the four camera views, RGB images, depth maps, and instance segmentation maps are provided as image files. Semantic LiDAR point clouds are stored as Apache Feather tables, in which each point holds its 3D coordinates together with semantic class and object identifiers. 3D object annotations and camera calibration are additionally provided in KITTI-compatible format. GNSS, IMU, weather, collision, and vehicle-control data are stored as per-scenario Feather tables.

\subsection{Anomaly Annotations}
\label{sec:anomaly-annotations}

For spatially localized anomalies, front-camera pixel masks are provided as single-channel PNG images, where zero denotes a normal pixel and non-zero values denote anomalous pixels. LiDAR anomaly labels are provided analogously as per-point labels in Feather tables.

Sensor-level labels accompany the corresponding camera and LiDAR annotations. Timestep-level annotations are provided as a per-scenario table containing the anomaly indicator, timestep index, anomalous object and class identifiers, and anomaly-specific metadata.

Timestep-level labels mark the interval during which an anomaly is actively applied, not its consequences. For erratic drivers, timesteps are labeled anomalous only while the abnormal steering is applied, and pixel masks are provided for the same interval; the subsequent state of the vehicle, for instance after a crash, is labeled normal (\eg, $t=274$ in \cref{fig:ffp-outlier-score-sequence-steer}). Detectors that respond to such aftermath therefore incur false positives at the sample, sensor, and timestep levels, whereas scenario-level labels are unaffected.

\end{document}